\pdfoutput=1
\documentclass{article}

\usepackage{microtype}
\usepackage{graphicx}
\usepackage{subcaption}
\usepackage{booktabs}

\usepackage{hyperref}

\usepackage[preprint]{icml2027}
\usepackage[T1]{fontenc}
\usepackage{inconsolata}

\hypersetup{pdfsubject={Preprint}}

\makeatletter
\renewcommand{\printAffiliationsAndNotice}[1]{\global\icml@noticeprintedtrue%
  {\let\thefootnote\relax\footnotetext{\hspace*{-\footnotesep}\ificmlshowauthors #1\unskip.\fi%
      \ifdefined\icmlcorrespondingauthor@text
         { }Correspondence to: \icmlcorrespondingauthor@text.
      \fi
    }
  }
}
\makeatother

\usepackage{amsmath}
\usepackage{amssymb}
\usepackage{mathtools}
\usepackage{amsthm}
\usepackage{colortbl}

\usepackage{xurl}
\usepackage[capitalize,noabbrev]{cleveref}
\theoremstyle{plain}
\newtheorem{proposition}{Proposition}[section]

\newtheorem{lemma}[proposition]{Lemma}

\definecolor{bestgreen}{RGB}{225, 240, 214}
\definecolor{secondyellow}{RGB}{255, 245, 207}
\newcommand{\best}[1]{\cellcolor{bestgreen}#1}
\newcommand{\second}[1]{\cellcolor{secondyellow}#1}

\definecolor{formalbar}{rgb}{0.290,0.325,0.337}
\definecolor{formalshade}{rgb}{0.925,0.941,0.976}
\newcommand{\epigraphbox}[1]{%
  \par\vspace{0pt plus 1pt}%
  \noindent\begingroup
  \setlength{\fboxsep}{0pt}%
  \colorbox{formalshade}{%
    {\color{formalbar}\vrule width 2pt}%
    \hspace{6pt}%
    \vbox{%
      \setlength{\parskip}{0pt}%
      \hsize=\dimexpr\linewidth-2pt-12pt\relax
      \kern 5.4pt
      \noindent #1\par
      \kern 5.2pt
    }%
    \hspace{6pt}%
  }%
  \endgroup
  \par\vspace{3pt plus 1pt minus 0.5pt}%
}

\icmltitlerunning{Poisson-Kernel Attention Initialization for Sparse MoE Pretraining}

\begin{document}

\twocolumn[
\icmltitle{Poisson-Kernel Attention Initialization for Sparse MoE Pretraining}

\icmlsetsymbol{equal}{*}

\vspace{-16pt}
\begin{icmlauthorlist}
\icmlauthor{Jiang Wu}{equal,ind}
\icmlauthor{Yutong Song}{equal,uci}
\icmlauthor{Fan Liu}{ind}
\icmlauthor{Jeff Lei Liang}{oracle}
\icmlauthor{Guanghe Cao}{gdm}
\icmlauthor{Hongbo Wang}{gdm}
\end{icmlauthorlist}

\icmlaffiliation{ind}{Independent Researcher}
\icmlaffiliation{uci}{University of California, Irvine}
\icmlaffiliation{oracle}{Oracle AI}
\icmlaffiliation{gdm}{Google DeepMind}

\vspace{0.02in}
\begin{center}
\small
\textsuperscript{1}Independent Researcher \quad
\textsuperscript{2}University of California, Irvine \quad
\textsuperscript{3}Oracle AI \quad
\textsuperscript{4}Google DeepMind\par\vspace{9pt}
{\fontsize{9pt}{11.5pt}\selectfont\normalfont
\renewcommand{\arraystretch}{1.12}%
\begin{tabular}{@{}l@{\hspace{0.85em}}l@{}}
\raisebox{-0.20\height}{\includegraphics[height=1.05em]{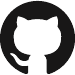}}\hspace{0.38em}\textbf{GitHub} &
\href{https://github.com/jiangwu25/Poisson-Init}{\texttt{github.com/jiangwu25/Poisson-Init}} \\
\raisebox{-0.22\height}{\includegraphics[height=1.14em]{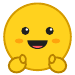}}\hspace{0.34em}\textbf{Hugging Face} &
\href{https://huggingface.co/hulehule/Poisson-Init}{\texttt{huggingface.co/hulehule/Poisson-Init}} \\
\raisebox{-0.20\height}{\includegraphics[height=1.05em]{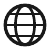}}\hspace{0.38em}\textbf{Project Page} &
\href{https://jiangwu.io/Poisson-Init/}{\texttt{jiangwu.io/Poisson-Init}}
\end{tabular}%
}
\end{center}

\icmlkeywords{Mixture of Experts, Attention Initialization, Rotary Position Embedding}

\vskip 0.08in
]

\printAffiliationsAndNotice{\icmlEqualContribution}

\begin{abstract}
Bias-free Rotary Position Embedding (RoPE) is standard in modern language models, yet at initialization it assigns all past tokens the same expected attention score. We find that this uniform starting point places positional learning at a zero-gradient saddle point and drives silent early-layer starvation in fine-grained sparse Mixture-of-Experts (MoE) pretraining: deeper layers escape first and capture local context, leaving shallow attention dormant and starving early routed experts of contextual signal. We propose \textbf{Poisson-Kernel Attention Initialization} (\textbf{Poisson Init}), which breaks this saddle across all layers at step zero by setting learnable pre-rotation query-key biases in closed form from RoPE's frequency hierarchy, shaping heads into local-to-global causal Poisson windows. Paired with per-head output projection rescaling to preserve initial variance, Poisson Init requires no extra hyperparameters and serves as a drop-in initialization for rotary attention without altering the attention operator or inference cost. In $5$B sparse MoE pretraining on $23.6$B tokens, Poisson Init mitigates early-layer starvation, keeping all attention and routed-expert layers active across depth while leaving heads free to specialize to content. Across convergence speed, validation loss, and downstream benchmarks, it consistently outperforms standard, architectural, auxiliary-loss, and positional baselines, reaching the final validation loss of standard pretraining in $35\%$ fewer tokens.
\end{abstract}

\section{Introduction}
\label{sec:intro}

In fine-grained sparse Mixture-of-Experts (MoE) pretraining, increasing expert sparsity under AdamW~\citep{loshchilov2019decoupled} exposes a silent early-layer pathology: despite balanced routing and smooth loss curves, routed experts in shallow layers stop updating early in training and shrink in norm~\citep{jin2025llal}, wasting early-layer capacity and limiting pretraining efficiency.
This degradation persists even in released open-weight MoE checkpoints such as MiMo-V2.5-Pro~\citep{mimov25} and Qwen3.5-35B-A3B~\citep{qwen35}, where shallow routed experts exhibit roughly $2$--$4.5\times$ smaller weight norms than deeper layers and, in severe cases, low-rank collapse (\Cref{app:moe-audit}).
To keep early layers expressive, current systems revert leading blocks to dense layers~\citep[e.g.,][]{deepseekv3,kimik2}, add explicit local-context modules~\citep[e.g.,][]{engram,marin_mochi}, or attach a temporary early-layer auxiliary loss (LLAL).
Yet these workarounds either alter the architecture or modify the training objective, and auxiliary supervision still distorts adjacent-layer specialization rather than activating every layer.
This motivates a simple question: can we keep all layers actively learning and accelerate standard sparse MoE pretraining?

\begin{figure}[t]
\centering
\includegraphics[width=\columnwidth]{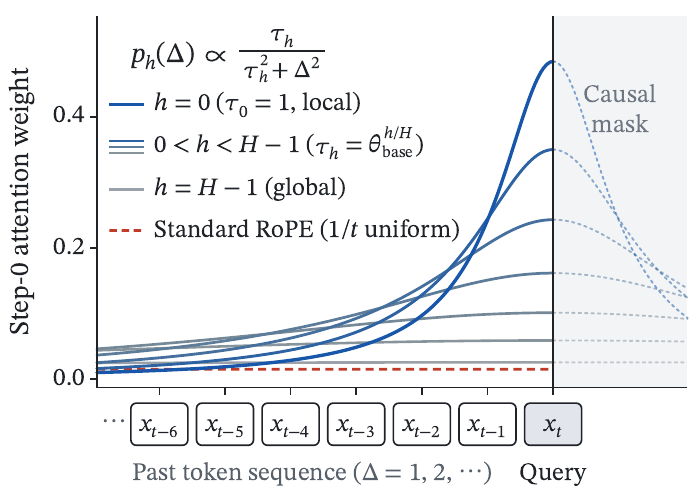}
\caption{
Step-zero causal attention weights at query $x_t$ over lookback $\Delta$.
Standard bias-free RoPE (red dashed) yields uniform $1/t$ positional weights across all heads, whereas \textbf{Poisson Init} (blue-to-gray) shapes $p_h(\Delta)$ into multi-scale Poisson windows $\kappa_h(\Delta) \propto \tau_h / (\tau_h^2 + \Delta^2)$ from local ($\tau_0 = 1$) to global ($\tau_{H-1}$) scales.
}
\label{fig:poisson-schematic}
\end{figure}

\begin{figure*}[t]
  \centering
  \includegraphics[width=0.975\textwidth]{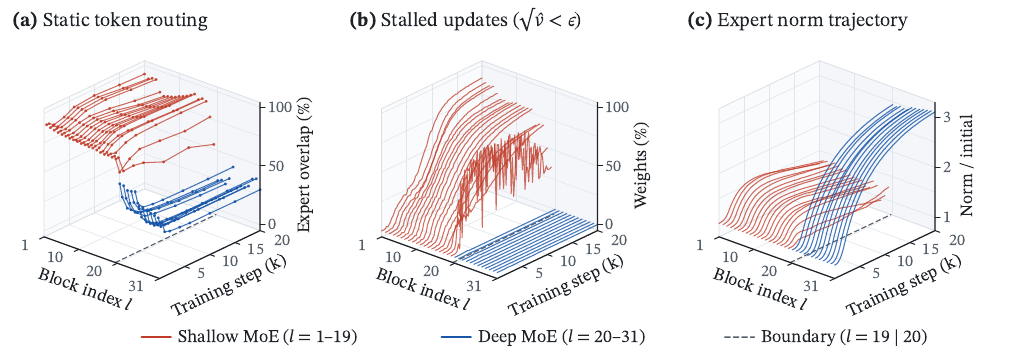}
\caption{
Routed-expert dynamics across MoE Blocks~$1$--$31$ over the first $20$k steps of standard $5$B pretraining ($\epsilon = 10^{-8}$): \textbf{(a)}~same-token top-$8$ routing overlap, \textbf{(b)}~stalled parameter share ($\sqrt{\hat{v}} < \epsilon$), and \textbf{(c)}~median expert Frobenius norm relative to initialization. Red and blue denote shallow ($l = 1$--$19$) and deep ($l = 20$--$31$) blocks.
}
  \label{fig:mechanism}
\end{figure*}

Doing so requires tracing this shallow expert starvation upstream of the MoE router to bias-free Rotary Position Embedding (RoPE) attention~\citep{su2024roformer}.
At initialization, zero-mean query and key projections give past tokens equal expected scores and couple positions only through a bilinear product of near-zero shared residual components, placing positional learning at a zero-gradient saddle point.
Deeper layers accumulate stronger shared residual energy and escape this saddle first; once they supply local context, shallow attention loses incentive to specialize and feeds largely context-free token representations to early routed experts.
Deprived of contextual variation, these shallow experts quickly exhaust learnable signal: diluted by sparse routing, their gradients fall below AdamW's $\epsilon$ floor while weight decay erodes their norms (\Cref{fig:mechanism}).

Motivated by this diagnosis, we introduce \textbf{Poisson-Kernel Attention Initialization} (\textbf{Poisson Init}), a closed-form scheme that breaks this positional saddle across every layer at step zero.
It adds learnable pre-rotation query and key biases derived from RoPE's frequency hierarchy, shaping the initial attention weights of each head $h$ over lookback distance $\Delta \ge 0$ into a causal Poisson window $\kappa_h(\Delta) \propto \tau_h / (\tau_h^2 + \Delta^2)$ with scales $\tau_h$ spaced geometrically from local to global context (\Cref{fig:poisson-schematic}).
To prevent sharp local windows from inflating residual variance, it rescales each head's slice of the attention output projection $W_o$ to match the variance of uniform attention, rather than zeroing $W_o$ and muting context at step zero.
Because neither modification alters the attention operator, Poisson Init applies directly to multi-head~\citep{vaswani2017attention}, grouped-query~\citep{ainslie2023gqa}, and multi-head latent attention~\citep{deepseekv2} under unmodified FlashAttention~\citep{dao2022flashattention}.

In $5$B sparse MoE pretraining, acting only at step zero wakes every layer while leaving heads free to specialize to content rather than stay locked in fixed windows.
Keeping full-depth sparse MoEs active therefore does not require hard-wiring dense early blocks, short convolutions, or fixed attention slopes~\citep{press2022train}; multi-scale positional priors can instead be supplied purely at initialization.
Our main contributions are as follows:
\begin{itemize}
\item We trace shallow MoE expert starvation upstream to bias-free RoPE, where deeper layers escape a positional saddle first and monopolize local context.
\item We propose \textbf{Poisson Init}, a closed-form initialization that shapes multi-scale Poisson windows from RoPE frequencies and rescales output projections to preserve initial variance, with no extra hyperparameters.
\item In $90$k-step pretraining of a $5$B sparse MoE, Poisson Init keeps all $31$ MoE blocks active, reaches standard training's final loss in $35\%$ fewer tokens, and raises mean downstream accuracy by $4.2$~points.
\end{itemize}
\section{Mechanistic Diagnosis}
\label{sec:mechanism}

\subsection{Silent Shallow Expert Starvation}
\label{sec:mech-starvation}

In sparse MoE pretraining, shallow routed experts silently shrink in weight norm despite smooth loss curves and balanced routing, whereas deeper ones grow normally (\Cref{fig:mechanism}c).
Under AdamW, this shrinkage occurs when a weight's second moment scale $\sqrt{\hat{v}}$ falls well below $\epsilon$: adaptive updates stall, leaving decoupled weight decay to dominate (\Cref{fig:mechanism}b).
Early in training, dense shared experts within the same shallow blocks avoid this stalling by accumulating gradients from all tokens, whereas sparse routing splits token traffic across routed experts and dilutes weak shallow gradients until $\sqrt{\hat{v}}$ drops below $\epsilon$.
Yet simply lowering $\epsilon$ restores expert norms without substantially recovering the functional contribution of shallow layers~\citep{jin2025llal}, showing that norm shrinkage reflects a deeper loss of learnable signal.

This loss of signal stems from the inputs to shallow experts, since MoE experts process each token independently and rely on upstream attention for surrounding context.
Under standard pretraining, however, deeper attention layers perform most of this context mixing while shallow ones contribute very little, leaving early representations determined almost entirely by each token's own identity and routing repeated tokens to nearly the same shallow experts across contexts (\Cref{fig:mechanism}a).
With both inputs and routing barely varying across contexts, shallow experts quickly fit a static function of token identity, after which their gradients fade.
Shallow expert starvation therefore originates in upstream attention, shifting the question to why shallow attention fails to capture local context during pretraining.

\subsection{Positional Learning and Layer Competition}
\label{sec:mech-saddle}

Under standard bias-free RoPE, independent zero-mean query and key projections give all prefix positions the same expected logit at initialization, leaving attention with no preference for local context.
To prefer nearby positions, queries and keys each need a component shared across tokens, which RoPE rotates into a positional logit that depends on relative distance.
Without biases, these shared components come solely from block~$l$'s sequence mean $\bar{x}_l$, giving the mean query $\bar{q}_l = W_{q,l}\bar{x}_l$ and mean key $\bar{k}_l = W_{k,l}\bar{x}_l$.
Because this positional logit is bilinear in $\bar{q}_l$ and $\bar{k}_l$, its gradient vanishes at the saddle point $(\bar{q}_l, \bar{k}_l) = (0, 0)$.
While content matching across tokens still receives gradients, standard initialization starts both means near zero, placing positional learning near this saddle.

Near this saddle, a linearized gradient flow model (\Cref{app:escape-theory}) shows that positional alignment between block~$l$'s mean query and key grows from an initial scale $\alpha_0 \ll 1$ at rate $r_l$ and escapes in time $n_l^\star$:
\begin{equation}
\label{eq:mech-saddle}
r_l \propto \chi_l g_l \frac{\ln T}{T}
\quad\text{and}\quad
n_l^\star \propto \frac{1}{r_l} \ln\frac{1}{\alpha_0}\,,
\end{equation}
where $\chi_l$ scales with the shared input energy $\|\bar{x}_l\|_2^2$, $g_l$ is the marginal utility of local context to block~$l$, and $\frac{\ln T}{T}$ reflects softmax gradient dilution over context length~$T$.
Because the sequence mean $\bar{x}_l$ accumulates along the residual stream, deeper blocks carry larger shared input energy early in training, giving them a higher $\chi_l$, faster growth rate $r_l$, and shorter escape time $n_l^\star$.
Coupling blocks through this residual stream turns that head start into layer competition (\Cref{app:competition-details}): once deeper blocks escape first and capture local context, the marginal utility $g_l$ drops in shallow blocks, suppressing $r_l$ before shallow heads can escape the saddle.
We observe this exact trajectory in standard pretraining, where the deep blocks with the highest shared input energy develop local attention first and trigger a sharp drop in shallow attention gradients (\Cref{fig:app-early-escape}).

Together, the positional saddle and layer competition set two conditions for an initialization remedy.
First, RoPE attention must start away from the $(0, 0)$ positional saddle at step zero: learnable query and key biases initialized at zero merely enter the same bilinear positional logit and begin at the same saddle.
Second, this initialization should cover \emph{every} block, because any block left near $(0, 0)$ remains prone to starvation once other blocks capture local context.
\section{Poisson-Kernel Attention Initialization}
\label{sec:method}

\begin{figure}[t]
  \centering
  \IfFileExists{figures/fig_method_arch.pdf}{%
    \includegraphics[width=\columnwidth]{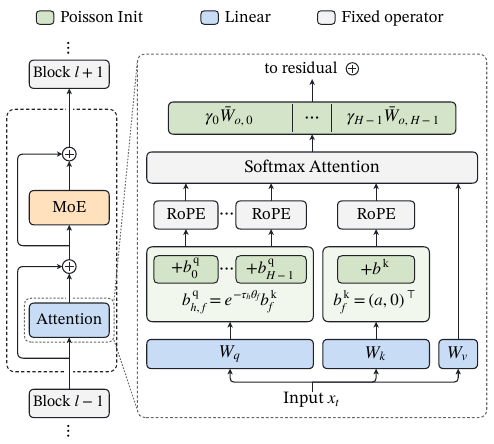}%
  }{%
    \fbox{\parbox[c][0.5\columnwidth][c]{0.86\columnwidth}{\centering\small figures/fig\_method\_arch.pdf}}%
  }
  \caption{
Overview of \textbf{Poisson Init} in a rotary attention block.
Learnable pre-rotation query biases $b^{\mathrm{q}}_h$ and a shared key bias $b^{\mathrm{k}}$ form step-zero multi-scale windows before RoPE, and per-head rescaling $\gamma_h \bar{W}_{o,h}$ matches uniform-attention output variance while leaving RoPE and Softmax Attention unchanged.
}
  \label{fig:poisson-arch}
\end{figure}

Poisson Init starts every block's rotary attention away from the positional saddle (\Cref{sec:mech-saddle}) without changing the attention operator: it initializes pre-rotation query--key biases so that heads form lookback windows from local to global (\Cref{sec:method-kernel}), and rescales each head's output projection to preserve initial variance (\Cref{sec:method-wo}; \Cref{fig:poisson-arch}, \Cref{alg:poisson-init}).

\subsection{Multi-Scale Poisson Rotary Biases}
\label{sec:method-kernel}

Consider a causal attention block with $H$ heads over token positions $t \in \{1, \dots, T\}$ with rotary position embeddings (RoPE).
Each head forms queries and keys of dimension $d_{\mathrm{qk}}$, of which $d_{\mathrm{rope}} = 2P$ coordinates are split into $P$ two-dimensional rotary planes.
At position $t$, plane $f \in \{0, \dots, P-1\}$ is rotated by $R(t\theta_f) \in \mathbb{R}^{2 \times 2}$ through the angle $t\theta_f$, with frequency $\theta_f = \rho^{-f}$ and step $\rho = \theta_{\mathrm{base}}^{1/P}$.

\textbf{Pre-rotation biases.}
Before applying $R(t\theta_f)$, we add a per-head bias to each rotary query and a shared bias to each rotary key on every plane $f$:
\begin{equation}
\label{eq:bias}
\tilde{q}_{h,f} = q_{h,f} + b^{\mathrm{q}}_{h,f}\,,
\qquad
\tilde{k}_{h,f} = k_{h,f} + b^{\mathrm{k}}_{f}\,,
\end{equation}
where $q_{h,f}, k_{h,f} \in \mathbb{R}^2$ are the rotary query and key of head $h \in \{0, \dots, H-1\}$ on plane $f$, and $b^{\mathrm{q}}_{h,f}, b^{\mathrm{k}}_{f} \in \mathbb{R}^2$ stack across planes into $b^{\mathrm{q}}_h, b^{\mathrm{k}} \in \mathbb{R}^{d_{\mathrm{rope}}}$.
When a query at position $t$ attends to a key $\Delta$ tokens earlier at position $t - \Delta$ ($0 \le \Delta < t$), taking the $1/\sqrt{d_{\mathrm{qk}}}$-scaled inner product after rotating $\tilde{q}_{h,f}$ and $\tilde{k}_{h,f}$ splits the attention logit into three terms:
\begin{equation}
\label{eq:logit-split}
\ell_h(t, \Delta) = \ell^{0}_h(t, \Delta) + c_h(t, \Delta) + s_h(\Delta)\,,
\end{equation}
where $\ell^{0}_h$ is the bias-free logit and $c_h$ collects the two cross terms pairing each bias with a token-dependent query or key.
In the bias--bias term, the query rotation $R(t\theta_f)$ and key rotation $R((t-\Delta)\theta_f)$ cancel to the relative rotation $R(-\theta_f\Delta)$, yielding a purely \emph{positional logit} that depends on $\Delta$ alone:
\begin{equation}
\label{eq:pos-logit}
s_h(\Delta) = \frac{1}{\sqrt{d_{\mathrm{qk}}}} \sum_{f=0}^{P-1} \bigl\langle b^{\mathrm{q}}_{h,f},\, R(-\theta_f \Delta)\, b^{\mathrm{k}}_{f} \bigr\rangle\,.
\end{equation}
At initialization, $\ell^{0}_h$ and $c_h$ have zero mean and the same marginal distribution at every lookback distance, so average attention across tokens closely follows head $h$'s \emph{positional attention}:
\begin{equation}
\label{eq:pos-attn}
p_h(\Delta) = \frac{\exp(s_h(\Delta))}{\sum_{\Delta'=0}^{t-1} \exp(s_h(\Delta'))}\,.
\end{equation}

\textbf{Poisson-kernel initialization.}
Zero is a saddle point of the bilinear form in \Cref{eq:pos-logit}: biases initialized at zero leave $p_h$ uniform and receive no gradient through the positional logit.
To break this saddle point, Poisson Init aligns the two biases on every plane and damps each head's query bias exponentially in frequency at a head-specific lookback scale $\tau_h$:
\begin{equation}
\label{eq:init}
b^{\mathrm{k}}_{f} = (a, 0)^\top\,,
\qquad
b^{\mathrm{q}}_{h,f} = e^{-\tau_h \theta_f}\, b^{\mathrm{k}}_{f}\,.
\end{equation}
Choosing the axis $(1, 0)^\top$ is without loss of generality under isotropic Gaussian weight initialization, while placing the damping $e^{-\tau_h \theta_f}$ on the query side lets a single key bias $b^{\mathrm{k}}$ serve all $H$ heads.
The shared amplitude $a$ and per-head scales $\tau_h$ are set in closed form with no free parameters:
\begin{equation}
\label{eq:params}
a^2 = 2 \sqrt{d_{\mathrm{qk}}}\, \ln \rho\,,
\qquad
\tau_h = \theta_{\mathrm{base}}^{\,h/H}\,.
\end{equation}
Here $\tau_h$ grows geometrically from $\tau_0 = 1$ token to $\tau_{H-1} = \theta_{\mathrm{base}}^{(H-1)/H}$ tokens across the inverse-frequency range $1/\theta_f$, while the factor $2$ in $a^2$ calibrates $\tau_h$ as head $h$'s median lookback distance (\Cref{eq:alpha}).

\textbf{Log-frequency Riemann sum and Poisson kernel.}
Substituting these biases into \Cref{eq:pos-logit}, each plane contributes a damped cosine of the lookback distance:
\begin{equation}
\label{eq:logit-poisson}
s_h(\Delta) = 2 \sum_{f=0}^{P-1} e^{-\tau_h \theta_f} \cos(\theta_f \Delta)\,\ln\rho\,,
\end{equation}
where the weight $e^{-\tau_h \theta_f}$ acts as a smooth low-pass filter keeping frequencies below $1/\tau_h$.
Softmax depends on $s_h$ only through the difference $s_h(\Delta) - s_h(0)$, which replaces each cosine with $\cos(\theta_f \Delta) - 1$.
Because the log-frequencies $\ln \theta_f = -f \ln \rho$ are uniformly spaced by $\ln \rho$, this difference is a Riemann sum in $\ln \theta$ ($\mathrm{d}\ln\theta = \mathrm{d}\theta / \theta$) that discretizes the Frullani integral:
\begin{equation}
\label{eq:frullani}
2 \int_0^\infty e^{-\tau_h \theta}\,\frac{\cos(\theta \Delta) - 1}{\theta}\,\mathrm{d}\theta = -\ln\!\Bigl(1 + \frac{\Delta^2}{\tau_h^2}\Bigr)\,.
\end{equation}
Exponentiating inside the softmax yields the half-plane Poisson kernel on $0 \le \Delta < t$:
\begin{equation}
\label{eq:kernel}
\kappa_h(\Delta) \propto \frac{\tau_h}{\tau_h^2 + \Delta^2}\,.
\end{equation}
Geometrically, head $h$ views the sequence from height $\tau_h$ above the query and weights each past token by its inverse squared straight-line distance, making the $H$ windows rescaled copies of a single profile spaced evenly on a log scale. Even with $P = 16$ discrete rotary planes, this log-frequency sum matches $\kappa_h$ within $< 0.05$ total-variation error for all $h \ge 1$ (\Cref{app:discretization}).

\textbf{Critical amplitude and median lookback.}
To see why the factor $2$ in \Cref{eq:params} is fixed rather than tuned, consider a general amplitude $a^2 = \alpha \sqrt{d_{\mathrm{qk}}}\, \ln \rho$ ($\alpha > 0$), which scales the Frullani integral by $\alpha/2$ and yields the power-law family
\begin{equation}
\label{eq:alpha}
\kappa_{h,\alpha}(\Delta) \propto (\tau_h^2 + \Delta^2)^{-\alpha/2}\,.
\end{equation}
For $\alpha \le 1$, its normalizer diverges with $t$, so local attention vanishes in long contexts.
For $\alpha > 1$, more than half of the mass leaks beyond $\tau_h$ when $1 < \alpha < 2$, whereas the window contracts inside $\tau_h$ when $\alpha > 2$.
Only $\alpha = 2$ splits the mass evenly at $\tau_h$, calibrating $\tau_h$ directly as the median lookback distance of head $h$ in long contexts and leaving Poisson Init with no free hyperparameters (\Cref{app:poisson-proofs}).

\subsection{Variance-Preserving Output Projection}
\label{sec:method-wo}

\textbf{Variance inflation.}
Each head projects its pooled value into the residual stream through an output slice $W_{o,h}$, so concentrating attention onto a few tokens inflates the variance written to the residual stream.
Under uncorrelated token values of equal variance, the pooled value variance of head $h$ at position $t$ is inversely proportional to its effective number of pooled tokens:
\begin{equation}
\label{eq:eff-tokens}
N_h = \frac{1}{\sum_{\Delta=0}^{t-1} p_h^2(\Delta)}\,.
\end{equation}
Whereas the Poisson kernel $\kappa_h$ pools $N_h \approx \pi \tau_h$ tokens, uniform attention pools $t$ tokens at position $t$, whose average variance across a sequence of length $T$ corresponds to the harmonic mean $N_{\mathrm{u}} = T / \sum_{t=1}^{T} t^{-1}$.
At $T = 4096$, the sharpest head pools only $4$ tokens against $N_{\mathrm{u}} \approx 460$ for uniform attention; under the standard initialization $\bar{W}_{o,h}$, it would therefore write with over a hundred times the sequence-averaged variance of a uniform head.

\textbf{Per-head rescaling.}
Setting $W_o = 0$ removes this variance spike, but blocks step-zero context delivery to the MoE layers as well as initial gradients into the value, query, key, and bias parameters.
We instead evaluate $N_h$ at mid-context $t_{\mathrm{mid}} = \lfloor T/2 \rfloor + 1$ and rescale each head's standard-initialized output slice via $W_{o,h} = \gamma_h \bar{W}_{o,h}$, where
\begin{equation}
\label{eq:gamma}
\gamma_h = \min\Bigl\{ 1,\, \sqrt{\frac{N_h}{N_{\mathrm{u}}}} \Bigr\}\,.
\end{equation}
Sharp heads ($N_h < N_{\mathrm{u}}$) then match the step-zero output variance of uniform attention, while wide heads remain unchanged ($\gamma_h = 1$).

\begin{algorithm}[t]
\small
\caption{Poisson Init for one rotary attention block}
\label{alg:poisson-init}
\renewcommand{\algorithmicrequire}{\textbf{Input:}}
\renewcommand{\algorithmicensure}{\textbf{Output:}}
\begin{algorithmic}[1]
\REQUIRE heads $H$, rotary planes $P$, query--key dimension $d_{\mathrm{qk}}$, RoPE base $\theta_{\mathrm{base}}$, sequence length $T$, output projection $\bar{W}_o$ at its standard initialization
\STATE $\rho = \theta_{\mathrm{base}}^{1/P}$; $\;\theta_f = \rho^{-f}$ for $f = 0, \dots, P-1$
\STATE $a^2 = 2 \sqrt{d_{\mathrm{qk}}}\, \ln \rho$; $\;b^{\mathrm{k}}_{f} = (a, 0)^\top$ for all $f$
\STATE $t_{\mathrm{mid}} = \lfloor T/2 \rfloor + 1$; $\;N_{\mathrm{u}} = T / \sum_{t=1}^{T} t^{-1}$
\FOR{$h = 0, \dots, H-1$}
\STATE $\tau_h = \theta_{\mathrm{base}}^{h/H}$; $\;b^{\mathrm{q}}_{h,f} = e^{-\tau_h \theta_f}\, b^{\mathrm{k}}_{f}$ for all $f$
\STATE $s_h(\Delta) = 2 \ln \rho \sum_{f} e^{-\tau_h \theta_f} \cos(\theta_f \Delta)$ \hfill $(\Delta < t_{\mathrm{mid}})$
\STATE $p_h = \operatorname{softmax}(s_h)$; $\;N_h = 1 / \sum_{\Delta=0}^{t_{\mathrm{mid}}-1} p_h^2(\Delta)$
\STATE $\gamma_h = \min\{ 1,\, \sqrt{N_h / N_{\mathrm{u}}} \}$; $\;W_{o,h} = \gamma_h \bar{W}_{o,h}$
\ENDFOR
\ENSURE trainable biases $b^{\mathrm{q}}, b^{\mathrm{k}}$ and the rescaled $W_o$
\end{algorithmic}
\end{algorithm}
\section{Experiments}
\label{sec:experiments}

\subsection{Setup}
\label{sec:exp-setup}

\textbf{Architecture.}
Our experiments build on the modern ultra-sparse MoE architecture established by DeepSeek-V3 and used across recent frontier models such as Kimi K2, Mistral Large 3~\citep{mistrallarge3}, and GLM-5~\citep{glm5}. In our backbone, each attention sublayer uses bias-free MLA, which compresses keys and values into a low-rank latent vector and splits queries and keys into non-rotary content dimensions and a shared RoPE subspace.

Following attention, Block~$0$ applies a dense SwiGLU network, whereas every subsequent block uses a fine-grained MoE layer combining many small SwiGLU routed experts with an always-active shared expert. Each MoE layer scores routed experts with independent sigmoid gates, balances load without auxiliary losses via a dynamically updated per-expert selection bias, and adds the renormalized top-$k$ expert outputs to the shared expert. While several of these systems add extra leading dense blocks or local-context modules, we omit such early-layer additions to isolate the core MoE backbone.
\begin{table*}[!t]
  \caption{
    Pretraining, layer utilization, and zero-shot downstream evaluation on the $5$B sparse MoE ($90$k steps, $23.6$B tokens).
    \textbf{Top:} validation loss from $1$k to $90$k steps, \textbf{Tokens Saved} to reach Base's final loss, and final \textbf{Active Layers} (of $31$ MoE blocks; solo masking $\Delta\mathcal{L} \ge 0.005$~nats) and \textbf{Stalled Params} ($\sqrt{\hat{v}} < 10^{-8}$).
    \textbf{Bottom:} zero-shot accuracy (\%) across eight benchmarks, eight-task mean (\textbf{Avg.}), and \textbf{LAMBADA} perplexity (\textbf{PPL}). Green and yellow mark best and second-best per column, including ties.
  }
  \label{tab:main-90k}
  \label{tab:main-20k}
  \label{tab:downstream-90k}
  \centering
  \begingroup
  \small
  \sbox0{\setlength{\tabcolsep}{0pt}\begin{tabular}{@{}l*{10}{r}}
    \toprule
    & \multicolumn{5}{c}{\textbf{Validation Loss (nats)} $\downarrow$} & & \multicolumn{2}{c}{\textbf{Attention}} & \multicolumn{2}{c}{\textbf{Routed Experts}} \\
    \cmidrule(lr){2-6} \cmidrule(lr){8-9} \cmidrule(l){10-11}
    \textbf{Method} & $1$k & $6$k & $20$k & $60$k & $90$k & \shortstack[r]{Tokens\\Saved $\uparrow$} & \shortstack[r]{Active\\Layers $\uparrow$} & \shortstack[r]{Stalled\\Params (\%) $\downarrow$} & \shortstack[r]{Active\\Layers $\uparrow$} & \shortstack[r]{Stalled\\Params (\%) $\downarrow$} \\
    \midrule
    Base & 4.0916 & 3.0179 & 2.7804 & 2.5805 & 2.4879 & --- & 15 & 22.1 & \second{28} & 35.3 \\
    ShortConv & 4.1177 & 2.9994 & 2.7469 & 2.5342 & 2.4367 & 21\% & 17 & 16.7 & \best{31} & 2.5 \\
    LLAL & 4.0760 & 2.9800 & 2.7291 & 2.5108 & 2.4093 & 28\% & 22 & 8.3 & 23 & \best{0.0} \\
    PosChannel & \second{3.9383} & \second{2.9669} & \second{2.7197} & \second{2.5011} & \second{2.3990} & \second{30\%} & \second{24} & \second{3.8} & \best{31} & 3.1 \\
    \addlinespace[3pt]
    \textbf{Poisson Init} & \best{3.8712} & \best{2.9394} & \best{2.6953} & \best{2.4809} & \best{2.3796} & \best{35\%} & \best{31} & \best{0.4} & \best{31} & \second{0.9} \\
    \bottomrule
  \end{tabular}}%
  \setlength{\tabcolsep}{\dimexpr(\textwidth-\wd0)/21\relax}%
  \begin{tabular}{@{}l*{10}{r}}
    \toprule
    & \multicolumn{5}{c}{\textbf{Validation Loss (nats)} $\downarrow$} & & \multicolumn{2}{c}{\textbf{Attention}} & \multicolumn{2}{c}{\textbf{Routed Experts}} \\
    \cmidrule(lr){2-6} \cmidrule(lr){8-9} \cmidrule(l){10-11}
    \textbf{Method} & $1$k & $6$k & $20$k & $60$k & $90$k & \shortstack[r]{Tokens\\Saved $\uparrow$} & \shortstack[r]{Active\\Layers $\uparrow$} & \shortstack[r]{Stalled\\Params (\%) $\downarrow$} & \shortstack[r]{Active\\Layers $\uparrow$} & \shortstack[r]{Stalled\\Params (\%) $\downarrow$} \\
    \midrule
    Base & 4.0916 & 3.0179 & 2.7804 & 2.5805 & 2.4879 & --- & 15 & 22.1 & \second{28} & 35.3 \\
    ShortConv & 4.1177 & 2.9994 & 2.7469 & 2.5342 & 2.4367 & 21\% & 17 & 16.7 & \best{31} & 2.5 \\
    LLAL & 4.0760 & 2.9800 & 2.7291 & 2.5108 & 2.4093 & 28\% & 22 & 8.3 & 23 & \best{0.0} \\
    PosChannel & \second{3.9383} & \second{2.9669} & \second{2.7197} & \second{2.5011} & \second{2.3990} & \second{30\%} & \second{24} & \second{3.8} & \best{31} & 3.1 \\
    \addlinespace[3pt]
    \textbf{Poisson Init} & \best{3.8712} & \best{2.9394} & \best{2.6953} & \best{2.4809} & \best{2.3796} & \best{35\%} & \best{31} & \best{0.4} & \best{31} & \second{0.9} \\
    \bottomrule
  \end{tabular}%
  \par\vspace{3.5pt}\noindent
  \sbox0{\setlength{\tabcolsep}{0pt}\begin{tabular}{@{}l*{10}{r}}
    \toprule
    & \multicolumn{9}{c}{\textbf{Zero-Shot Accuracy (\%)} $\uparrow$} & \textbf{LAMBADA} \\
    \cmidrule(lr){2-10} \cmidrule(l){11-11}
    \textbf{Method} & HellaSwag & PIQA & ARC-E & ARC-C & SciQ & WinoGrande & OpenBookQA & LAMBADA & \textbf{Avg.} & PPL $\downarrow$ \\
    \midrule
    Base & 49.3 & 70.8 & 60.7 & 33.4 & 77.9 & 55.0 & 36.6 & 39.1 & 52.8 & 24.53 \\
    ShortConv & 51.9 & 71.3 & 62.0 & 34.6 & 78.2 & 55.1 & 37.4 & 40.8 & 53.9 & 22.69 \\
    LLAL & 53.8 & 71.9 & 64.1 & \second{36.8} & 80.4 & \second{55.2} & 37.6 & 42.3 & 55.3 & \second{19.27} \\
    PosChannel & \second{54.1} & \second{72.8} & \best{65.8} & 36.5 & \second{81.6} & \second{55.2} & \best{41.2} & \second{42.8} & \second{56.2} & 19.77 \\
    \addlinespace[3pt]
    \textbf{Poisson Init} & \best{54.9} & \best{73.6} & \second{65.7} & \best{37.7} & \best{85.4} & \best{55.5} & \second{39.8} & \best{43.4} & \best{57.0} & \best{17.88} \\
    \bottomrule
  \end{tabular}}%
  \setlength{\tabcolsep}{\dimexpr(\textwidth-\wd0)/21\relax}%
  \begin{tabular}{@{}l*{10}{r}}
    \toprule
    & \multicolumn{9}{c}{\textbf{Zero-Shot Accuracy (\%)} $\uparrow$} & \textbf{LAMBADA} \\
    \cmidrule(lr){2-10} \cmidrule(l){11-11}
    \textbf{Method} & HellaSwag & PIQA & ARC-E & ARC-C & SciQ & WinoGrande & OpenBookQA & LAMBADA & \textbf{Avg.} & PPL $\downarrow$ \\
    \midrule
    Base & 49.3 & 70.8 & 60.7 & 33.4 & 77.9 & 55.0 & 36.6 & 39.1 & 52.8 & 24.53 \\
    ShortConv & 51.9 & 71.3 & 62.0 & 34.6 & 78.2 & 55.1 & 37.4 & 40.8 & 53.9 & 22.69 \\
    LLAL & 53.8 & 71.9 & 64.1 & \second{36.8} & 80.4 & \second{55.2} & 37.6 & 42.3 & 55.3 & \second{19.27} \\
    PosChannel & \second{54.1} & \second{72.8} & \best{65.8} & 36.5 & \second{81.6} & \second{55.2} & \best{41.2} & \second{42.8} & \second{56.2} & 19.77 \\
    \addlinespace[3pt]
    \textbf{Poisson Init} & \best{54.9} & \best{73.6} & \second{65.7} & \best{37.7} & \best{85.4} & \best{55.5} & \second{39.8} & \best{43.4} & \best{57.0} & \best{17.88} \\
    \bottomrule
  \end{tabular}
  \endgroup
\end{table*}

\textbf{Scale and training.}
We instantiate this backbone at the $5$B scale ($4.89$B total and $0.24$B active parameters) with $L = 32$ blocks of hidden size $d = 768$, $H = 16$ MLA heads ($d_{\mathrm{qk}} = 96$, $P = 16$ rotary planes, $\theta_{\mathrm{base}} = 10^4$), and $k = 8$ of $E = 512$ routed experts selected per token in Blocks~$1$ through $31$. In our main runs, we pretrain this model over a full $90{,}000$-step ($23.6$B-token) cosine schedule on FineWeb-Edu~\citep{penedo2024fineweb} with sequence length $T = 4096$ and $0.26$M tokens per step using AdamW ($\epsilon = 10^{-8}$), keeping data order and random seeds identical across runs. For ablations over structured priors and method components, we run $6$k- and $20$k-step sweeps under the same data and optimization protocol. Across these runs, \textbf{Base} denotes standard pretraining optimized solely with the language modeling loss, whereas \textbf{Poisson Init} retains this objective, applies \Cref{alg:poisson-init} at step zero, and trains its pre-rotation biases at the standard $1\times$ learning rate with zero weight decay. For evaluation, we track validation loss throughout pretraining on a fixed held-out $4$M-token split. On the final $90$k-step checkpoints, we measure zero-shot performance across eight standard benchmarks with \texttt{lm-evaluation-harness}~\citep{eval-harness} and perform inference-time shallow-expert masking to test reliance on shallow experts (full hyperparameter and metric details in \Cref{app:arch-hparams,app:metrics-def}).

\subsection{Baselines}
\label{sec:baselines}

We compare against three baseline families targeting early-layer starvation (\Cref{app:alt-kernels}).

\textbf{Early-layer training interventions.}
Keeping the backbone architecture unchanged, this approach applies language modeling supervision directly to shallow blocks early in training. \textbf{LLAL} attaches a temporary auxiliary loss after the first MoE block (Block~$1$) using the model's final normalization layer and output head while linearly annealing it to zero.

\begin{figure*}[!t]
  \centering
  \includegraphics[width=1\textwidth]{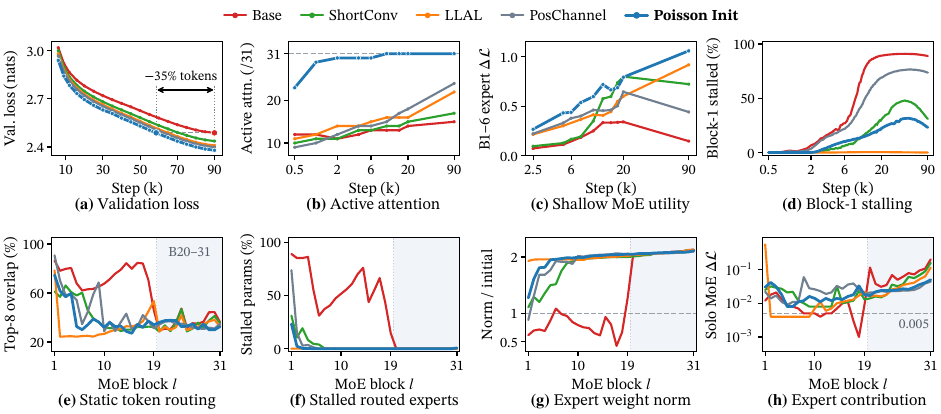}
  \caption{
Quantitative comparison of the five $90$k-step $5$B sparse MoE pretraining runs.
\textbf{Training dynamics (top):} over training, we track \textbf{(a)}~validation loss alongside how \textbf{(b)}~upstream attention activation relates to \textbf{(c)}~shallow routed-expert utility (joint removal loss rise $\Delta\mathcal{L}$ across B1--B6) and \textbf{(d)}~Block-$1$ parameter stalling.
\textbf{Layerwise breakdown (bottom):} on the final checkpoints, we resolve across all $31$ MoE blocks how each method shapes \textbf{(e)}~same-token top-$8$ routing overlap, \textbf{(f)}~parameter stalling, \textbf{(g)}~weight norms relative to initialization, and \textbf{(h)}~single-block expert removal $\Delta\mathcal{L}$.
Active blocks satisfy single-block removal $\Delta\mathcal{L} \ge 0.005$~nats, stalled parameters satisfy $\sqrt{\hat{v}} < 10^{-8}$, and background shading in the bottom row marks the deep MoE blocks (B20--31).
}
  \label{fig:main-loss}
  \label{fig:dynamics-heads}
  \label{fig:moe-recovery}
\end{figure*}

\textbf{Local context augmentation.}
Rather than modifying attention or the training loss, this approach supplies neighboring-token context to shallow experts through an explicit local pathway. \textbf{ShortConv} implements this pathway in the shallow-to-middle MoE blocks (Blocks~$1$ through $19$) using a residual causal depthwise convolution motivated by recent short-con\-vo\-lu\-tion designs~\citep{inkling}. This convolution takes each block's normalized MoE input $z_t$ and mixes in features from the three preceding positions using learnable per-channel weights $\{w_\delta\}_{\delta=1}^{3}$, feeding $z'_t = z_t + \sum_{\delta=1}^{3} w_\delta \odot z_{t-\delta}$ to the router and experts.

\textbf{Learnable positional parameterization.}
Moving inside attention, this approach tests whether local preferences emerge from training alone by giving rotary queries and keys learnable positional offsets without prescribing structured windows. \textbf{PosChannel} forms these offsets in Blocks~$0$ through $19$ by passing a fixed token-shared random vector through the existing projections, allowing the offsets to evolve with the projection weights.

\subsection{Pretraining Performance and Layer Utilization}
\label{sec:main-results}

\textbf{Pretraining performance.}
Across the $90{,}000$-step schedule, Poisson Init achieves the lowest validation loss from step~$1$k through convergence, outperforming Base and all three competing remedies (\Cref{tab:main-90k}, top; \Cref{fig:main-loss}a). Its initial $0.22$-nat lead over Base at step~$1$k narrows to $0.0785$~nats by step~$6$k before widening steadily during cosine decay to $0.1083$~nats at step~$90$k ($2.3796$ vs.\ $2.4879$), where Poisson Init also beats the three competing remedies by $0.0194$--$0.0571$~nats. These loss margins translate directly into token savings: Poisson Init reaches Base's fully annealed $90$k loss at step~$58.6$k ($35\%$ fewer tokens, at a learning rate of $2.1 \times 10^{-4}$ partway through cosine decay) and matches the final losses of ShortConv, LLAL, and PosChannel in $22\%$, $14\%$, and $11\%$ fewer tokens, respectively.

\textbf{Layer utilization.}
These loss and token savings reflect sharp differences in layer and parameter utilization at convergence (\Cref{tab:main-90k}, top right). In Base, early-layer starvation never self-heals: $22.1\%$ of attention parameters and $35.3\%$ of routed-expert parameters remain stalled, and $16$ of $31$ MoE attention layers stay inactive. The competing remedies substantially reduce parameter stalling yet still fail to wake the full stack, leaving $7$--$14$ attention layers inactive at the end of pretraining, along with $8$ routed-expert layers under LLAL. Only Poisson Init activates all $31$ of $31$ MoE layers in both attention and routed experts while holding stalled parameters below $1\%$ ($0.4\%$ and $0.9\%$, respectively).

\begin{figure*}[!t]
  \centering
  \includegraphics[width=0.95\textwidth]{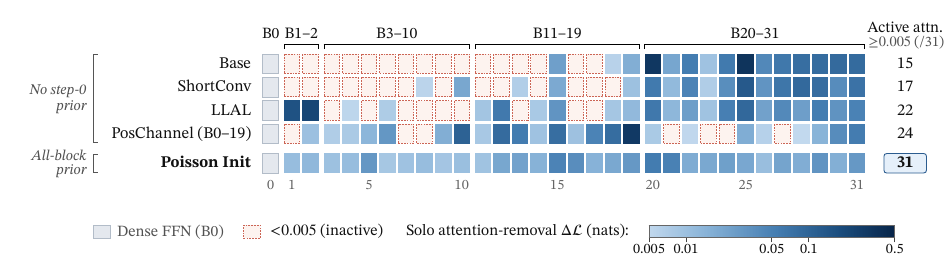}
   \caption{
    Per-block attention contribution after $90$k-step pretraining for the $5$B sparse MoE.
    Each cell reports the loss rise $\Delta\mathcal{L}$ from removing that block's attention output, and the right column counts active MoE blocks ($\Delta\mathcal{L} \ge 0.005$~nats across B1--B31, excluding dense B0).
    Baselines leave shallow or uninitialized deep bands largely inactive, whereas \textbf{Poisson Init} activates all $31$ blocks.
  }
  \label{fig:attn-small-multiples}
\end{figure*}

\subsection{Layerwise Analysis and Training Dynamics}
\label{sec:analysis}

\textbf{Layerwise attention contribution.}
\Cref{fig:attn-small-multiples} resolves where those inactive attention layers fall along depth. In Base, deep blocks monopolize attention, leaving $16$ of $19$ shallow and middle MoE blocks inactive (including all of Blocks~$1$--$14$): jointly masking attention across Blocks~$1$--$19$ raises loss by only $+0.22$~nats, versus $+5.28$~nats across deep Blocks~$20$--$31$. Remedies that bypass attention or supervise a single shallow block fail to break this monopoly: ShortConv still leaves $14$ shallow and middle blocks inactive ($+0.44$~nats jointly), whereas attaching LLAL after Block~$1$ concentrates contribution onto Blocks~$1$ and $2$ ($\Delta\mathcal{L} = 0.16$ and $0.21$~nats) and leaves six of the eight blocks in Blocks~$3$--$10$ inactive. Even inside attention, restricting unstructured offsets to Blocks~$0$--$19$ in PosChannel wakes middle layers first, leaving Blocks~$1$, $7$, and $8$ inactive within that span while starving four of the twelve uninitialized deep blocks in Blocks~$20$--$31$ ($+0.34$~nats jointly). Seeding multi-scale attention windows across all $32$ blocks from step zero in Poisson Init eliminates these inactive bands, balancing joint contributions across shallow and middle versus deep blocks ($+3.41$ and $+1.44$~nats) without overloading Blocks~$1$ and $2$ ($\Delta\mathcal{L} \le 0.013$~nats).

\textbf{Decoupling positional offsets from residual states.}
Expressing these step-zero windows through pre-rotation attention biases also keeps static positional addressing out of the residual stream and content weights. Without such biases, Base, ShortConv, and LLAL synthesize positional offsets through token-shared sequence means (\Cref{sec:mech-saddle}), consuming $26.9\%$--$37.3\%$ of normalized residual energy ($\|\bar{x}_l\|_2^2 / \mathbb{E}\|x_{l,t}\|_2^2$) and $63.5\%$--$85.4\%$ of rotary-key energy yet yielding only $3.34$--$5.33$~logits of local selectivity (peak score at lookback $\Delta = 1$ above the $\Delta \in [2, 64]$ median). Under Poisson Init, the pre-rotation biases and their query--key coupling instead supply $7.27$~logits of local selectivity ($5.68$ from the biases alone), cutting token-shared residual and rotary-key energy to $8.6\%$ and $28.0\%$ (just $0.26$ content-mean logits). Freed from synthesizing static offsets, token-varying content queries $q_h(t)$ can dynamically modulate lookback distance through the rotary cross-term $c_h(t,\Delta)$ in \Cref{eq:logit-split}.

\textbf{Shallow MoE recovery and expert contribution.}
Waking shallow attention from step zero mixes surrounding context into early representations, cutting the residual variance explained by single-token identity after Blocks~$10$ and $19$ from $95\%$ and $88\%$ in Base to $56\%$ and $34\%$ under Poisson Init. Richer upstream context reverses shallow MoE starvation across \Cref{fig:main-loss}e--g: same-token top-$8$ routing overlap across Blocks~$1$--$17$ drops from $74.9\%$ in Base to $40.1\%$ under Poisson Init, approaching the $30\%$--$38\%$ range of deep Blocks~$20$--$31$ (panel~e), which prevents routed-expert updates from stalling (panel~f) and restores shallow expert norms (panel~g). In Base, median expert norms sit at $0.43$--$1.27\times$ initialization across Blocks~$1$--$19$ (below $1\times$ in $17$ of $19$ blocks, vs.\ $2.03$--$2.13\times$ in Blocks~$20$--$31$), and PosChannel still leaves Block~$1$ expert norms at $0.88\times$ where its attention stays inactive; Poisson Init sustains $1.28$--$2.05\times$ across Blocks~$1$--$19$. Moreover, because starvation stems from missing upstream context rather than sparse routing alone, dense early FFNs suffer the same deficit (\Cref{app:base-starvation-details}): in Base, masking the dense Block~$0$ FFN raises loss by only $+0.03$~nats and dense shared experts in Blocks~$1$--$4$ reach $58.1\%$--$78.9\%$ parameter stalling by step~$90$k, whereas Poisson Init raises Block~$0$ FFN utility to $+1.78$~nats and clears shared-expert stalling ($0.0\%$).

For routed experts, however, restored update activity and weight norms still do not guarantee functional contribution, as LLAL leaves eight routed-expert layers inactive despite $0.0\%$ stalling (\Cref{tab:main-90k}; \Cref{fig:main-loss}h). Solo expert masking reveals why: localizing LLAL's auxiliary objective immediately after Block~$1$ concentrates utility heavily onto Block~$1$ ($\Delta\mathcal{L} = 0.57$~nats) while depressing all eight layers in Blocks~$2$--$9$ to $\Delta\mathcal{L} = 0.004$~nats, even $86$k steps after its initial $4$k auxiliary phase ends. Under the same criterion, Base falls below the $0.005$-nat threshold only in middle Blocks~$11$, $17$, and $18$, whereas Poisson Init keeps expert utility above threshold across every MoE block without a localized spike.

\textbf{Training dynamics.}
Tracking utilization across the $90$k-step trajectory shows that full-depth activation under Poisson Init emerges early, reaching $29$ active MoE attention blocks by step~$1$k, $30$ across steps~$2$k--$6$k, and all $31$ from step~$10$k onward, whereas every baseline plateaus below full depth (\Cref{fig:main-loss}b). This sustained upstream attention keeps shallow routed experts gaining utility throughout cosine decay rather than eroding late in training (panel~c): the loss rise from jointly masking routed experts across Blocks~$1$--$6$ climbs to $+1.06$~nats under Poisson Init, whereas it peaks at $+0.34$~nats at step~$20$k before decaying to $+0.15$~nats by step~$90$k in Base and recedes from $+0.65$ to $+0.44$~nats in PosChannel. This late erosion tracks routed-expert stalling in Block~$1$ (panel~d), which persists at $88.9\%$ in Base and relapses from $22\%$ at step~$6$k to $73.7\%$ by step~$90$k in PosChannel where Block~$1$ attention stays dormant. Supplying step-zero local context prevents this relapse, holding final Block~$1$ stalling to $31.0\%$ in ShortConv and $23.2\%$ in Poisson Init (after peaking below $32\%$ midway through training).

\subsection{Downstream Evaluation}
\label{sec:downstream}

Zero-shot evaluation across eight standard benchmarks confirms that full-depth utilization translates into stronger downstream performance: across the ten evaluation columns of \Cref{tab:downstream-90k} (bottom), Poisson Init ranks first on eight and second on the remaining two, raising eight-task mean accuracy from $52.8\%$ in Base to $57.0\%$ ($+4.2$~points). Gains over Base are especially pronounced on context-sensitive LAMBADA prediction, where Poisson Init lifts accuracy from $39.1\%$ to $43.4\%$ and reduces perplexity from $24.53$ to $17.88$. LAMBADA also shows that aggregate validation loss alone does not determine downstream quality: despite achieving lower validation loss than LLAL, PosChannel yields worse LAMBADA perplexity ($19.77$ vs.\ $19.27$), consistent with its inactive deep attention layers in Blocks~$20$--$31$ (\Cref{fig:attn-small-multiples}) and extensive formation of attention sinks ($62.8$ vs.\ $5.0$ sink heads; \Cref{app:head-adaptation}).

Masking routed experts at inference confirms that Poisson Init's downstream gains rely directly on active early-layer capacity (\Cref{app:downstream-masking}). Zeroing routed experts across Blocks~$1$--$6$ barely perturbs Base ($-1.4$ mean accuracy points), remains muted in PosChannel ($-4.3$), and is front-loaded in LLAL ($-4.9$ on Blocks~$1$--$3$, vs.\ $-2.1$ further across Blocks~$4$--$6$). Under Poisson Init, mean accuracy drops by $4.1$~points on Blocks~$1$--$3$ and $11.5$~points across Blocks~$1$--$6$, where LAMBADA perplexity reaches $132.36$.

\subsection{Initialization Variants, Head Adaptation, and Ablations}
\label{sec:design-ablations}

\begin{table}[tbp]
  \caption{
  Structured attention priors on the $5$B sparse MoE at step~$6$k ($1.6$B tokens).
  \textbf{Attn.\ Active} counts MoE blocks with solo attention-masking $\Delta\mathcal{L} \ge 0.005$~nats in B1--19 ($19$), B20--31 ($12$), and all $31$ blocks; \textbf{Experts Stalled} is the percentage of routed-expert parameters with $\sqrt{\hat{v}} < 10^{-8}$. Bold marks best per column.
}
  \label{tab:cross-family-6k}
  \label{tab:alt-kernels}
  \centering
  \begingroup
  \footnotesize
  \setlength{\tabcolsep}{2.5pt}
  \begin{tabular*}{\columnwidth}{@{\extracolsep{\fill}}l*{5}{r}@{}}
    \toprule
    & \textbf{Val.\ Loss} $\downarrow$ & \multicolumn{3}{c}{\textbf{Attn.\ Active} $\uparrow$} & \textbf{Experts} \\
    \cmidrule(lr){3-5} \cmidrule(l){6-6}
    \textbf{Method} & $6$k & B1--19 & B20--31 & All & \shortstack[r]{Stalled\\(\%) $\downarrow$} \\
    \midrule
    Base & $3.0179$ & $2$ & $11$ & $13$ & $21.2$ \\
    \addlinespace[3pt]
    Local (Shallow) & $2.9498$ & $\mathbf{19}$ & $1$ & $20$ & $\mathbf{0.3}$ \\
    \addlinespace[3pt]
    Local & $2.9415$ & $18$ & $\mathbf{12}$ & $\mathbf{30}$ & $0.4$ \\
    Frequency Ladder & $2.9417$ & $17$ & $\mathbf{12}$ & $29$ & $1.2$ \\
    \textbf{Poisson Init} & $\mathbf{2.9394}$ & $\mathbf{19}$ & $11$ & $\mathbf{30}$ & $0.5$ \\
    \bottomrule
  \end{tabular*}
  \endgroup
\end{table}

\textbf{Initialization variants and training overhead.}
At step~$6{,}000$, methods without a step-zero attention prior improve validation loss only modestly over Base ($2.9669$--$2.9994$ across ShortConv, LLAL, and PosChannel vs.\ $3.0179$ for Base), leaving $4.5\%$--$9.3\%$ of attention parameters stalled and only $13$ to $15$ attention layers active (\Cref{tab:app-6k-extra}).
To evaluate alternative step-zero priors under the same pre-rotation bias parameterization, \Cref{tab:cross-family-6k} compares Poisson Init against \textbf{Local}, which targets discrete offsets $\Delta \in \{1, 2, 3, 4\}$ on four heads per block with zeroed slices of $W_o$, and \textbf{Frequency Ladder}, which spans local to global scales via hard low-pass RoPE frequency cutoffs ($f \ge h$ on head $h$) and zeroed $W_o$.
Restricting Local to Blocks~$0$--$19$ (\textbf{Local (Shallow)}) wakes all $19$ shallow and middle MoE blocks but starves uninitialized deep Blocks~$20$--$31$ ($1$ of $12$ active and $2.9498$ loss), directly confirming cross-layer competition.
Full-depth priors instead keep $29$--$30$ attention layers and all $31$ routed-expert layers active while reducing mean attention stalling to $0.0\%$; among them, Poisson Init achieves the lowest step-$6$k loss ($2.9394$) without hand-picked offset lists, tuned bias amplitudes, or zeroed $W_o$.
In terms of training overhead, Poisson Init's pre-rotation biases add only $544$ learnable scalars per block without altering the attention operator, keeping per-step runtime within $1\%$ of Base versus $+4\%$ for ShortConv and $+5\%$ during LLAL's auxiliary phase.

\textbf{Head adaptation and ablations.}
Because Poisson Init sets these learnable biases only at step zero, it does not lock heads into fixed positional windows: by step~$20$k, $375$ of the $512$ heads become focused and content-selective (vs.\ $220$--$292$ across baselines).
Through step~$90$k, the head population also retains scale coverage from local to global alongside the lowest attention entropy among compared methods (\Cref{app:head-adaptation}).
Turning to controlled $20$k-step ablations (\Cref{app:ablations-5b}), zeroing the output projection at step zero ($W_o = 0$) instead of rescaling it leaves five attention blocks inactive ($26/31$ vs.\ $31/31$ active) and worsens validation loss by $0.0080$~nats.
Within the same ablation suite, lowering AdamW $\epsilon$ on routed experts yields no further gain.

\section{Related Work}
\label{sec:related-work}

Fine-grained sparse MoE models~\citep{dai2024deepseekmoe,krajewski2024scaling} with auxiliary-loss-free load balancing~\citep{wang2025auxiliary} scale capacity at low active compute, yet under AdamW their shallow routed experts suffer update stalling and norm shrinkage~\citep{wen2026hyperball}, which \citet{jin2025llal} mitigate with temporary early-layer auxiliary supervision. Frontier systems instead modify early blocks with dense layers~\citep{deepseekv3,kimik2}, short convolutions, or $n$-gram lookups~\citep{allenzhu2025canon,inkling,marin_mochi,engram}.

We instead trace this starvation upstream to standard RoPE~\citep{su2024roformer}, whose frequency planes separate local positional focus from broader context~\citep{barbero2025round} yet start at uniform attention without biases. Unlike permanent distance-decay biases that alter the attention operator~\citep{press2022train,chi2022kerple}, non-rotary attention initializations~\citep{dascoli2021convit,trockman2023mimetic}, or zero-initialized output projections that mute step-zero context~\citep{bachlechner2021rezero}, Poisson Init shapes multi-scale step-zero windows from RoPE frequencies with variance-matched outputs and leaves every head free to adapt.
\section{Conclusion}
\label{sec:conclusion}

Shallow expert starvation in sparse MoE pretraining originates upstream in rotary attention with bias-free RoPE: deeper blocks escape an initial zero-gradient positional saddle first and leave shallow attention dormant, depriving early experts of contextual signal (\Cref{sec:mechanism}).
Poisson Init resolves this cross-layer race at step zero by turning RoPE's frequency hierarchy into multi-scale Poisson windows with matched output variance across every block, without altering the model architecture, attention kernel, or training objective (\Cref{sec:method}).
By keeping attention and routed experts active across the entire stack from initialization, Poisson Init substantially accelerates pretraining and improves downstream transfer (\Cref{sec:experiments}).
More broadly, these results show that inductive priors often hard-wired as permanent architectural modifications can instead be seeded purely through initialization, unlocking full-depth capacity early in training while leaving heads and representations free to specialize to content.

\bibliography{custom}
\bibliographystyle{icml2027}

\newpage
\appendix
\crefalias{section}{appendix}
\crefalias{subsection}{appendix}
\onecolumn
\raggedbottom
\noindent\textbf{Appendix Overview.}
\Cref{app:moe-audit} documents early-layer starvation in open-weight checkpoints and $5$B pretraining; \Cref{app:ablations} presents $512$-head adaptation, $W_o$ and $\epsilon$ ablations, LLAL hybrids, router load balance, intermediate step-$6$k/$20$k attention profiles, and downstream shallow-expert masking; \Cref{app:escape-theory} derives positional saddle escape and cross-layer competition; \Cref{app:kernels} provides closed-form Poisson-kernel proofs, discretization/variance checks, and attention-variant implementation; \Cref{app:setup-probes} details architecture hyperparameters, baselines, evaluation metrics, and numerical stability; and \Cref{app:limitations} discusses limitations.
\vspace{4pt}

\section{Early-Layer Starvation in Sparse MoE}
\label{app:moe-audit}

\subsection{Open-Weight MoE Models}
\label{app:open-moe-audit}

\begin{figure}[!htbp]
  \centering
  \includegraphics[width=0.76\textwidth]{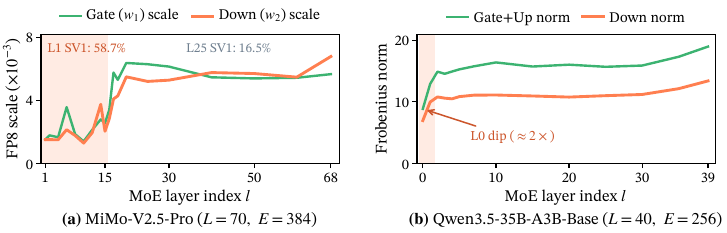}
  \caption{
    Layerwise routed-expert weight magnitudes in open-weight sparse MoE checkpoints: \textbf{(a)}~FP8 quantization scales in MiMo-V2.5-Pro (averaged over $8$ experts per layer) and \textbf{(b)}~Frobenius norms in Qwen3.5-35B-A3B-Base ($2$ experts per layer).
  }
  \label{fig:app-open-moe}
\end{figure}

We inspect layerwise routed-expert weight statistics in released open-weight sparse MoE checkpoints as observational structural evidence (\Cref{fig:app-open-moe}).
In MiMo-V2.5-Pro ($L = 70,\; E = 384$), routed experts across shallow Layers~$1$--$15$ carry $1.8$--$4.5\times$ smaller FP8 quantization-scale norms~\citep{micikevicius2022fp8} on gate $w_1$ than deep Layers~$17$--$68$ (\Cref{fig:app-open-moe}a).
These shallow gate projections also suffer near-rank-$1$ directional collapse: at Layer~$1$, each dequantized $w_1$ concentrates $58.7\%$ of its singular-value energy in its top singular vector with $0.43$ mean inter-expert $|\cos|$, compared with $16.5\%$ and $0.03$ at Layer~$25$.
Qwen3.5-35B-A3B-Base ($L = 40,\; E = 256$) shows a milder leading-layer norm dip of $\approx 2\times$ at Layers~$0$--$1$ relative to Layers~$7$--$39$ without collinear collapse ($|\cos| \le 0.013$; \Cref{fig:app-open-moe}b).

By contrast, Marin-Snowball-67B-A2B~\citep{marin_issue8818} is trained with sphere-projected Hyperball/AdamH updates that hold matrix norms fixed during optimization, serving as a norm-constrained reference.
Under spherical projection, routed-expert Frobenius norms stay uniform across depth ($16.6$--$18.2$, with routed-to-shared RMS ratio $0.93$--$1.03$).
However, unconstrained shallow routing and attention-gate parameters inflate by $4$--$24\times$ ($320.1$ router norm and $15.8$ gate norm at Layer~$0$, vs.\ $13.3$--$15.3$ and $2.0$--$3.5$ at Layers~$23$--$25$). Fixing expert norms alone thus shifts rather than eliminates early-layer optimization pressure.

\subsection{Starvation Dynamics in \texorpdfstring{$5$B}{5B} Pretraining}
\label{app:base-starvation-details}

\begin{figure}[!htbp]
  \centering
  \includegraphics[width=0.86\textwidth]{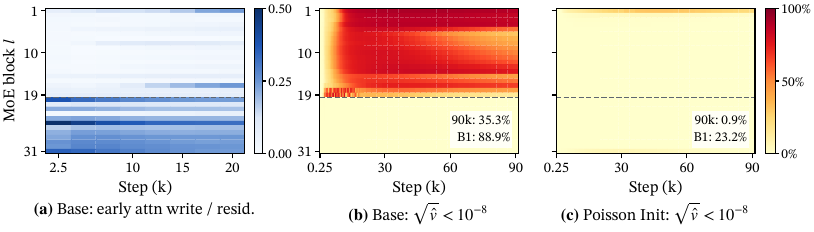}
  \caption{
    Starvation dynamics across MoE Blocks~$1$--$31$ over $90$k steps in $5$B pretraining: \textbf{(a)}~early ($2.5$k--$20$k) attention-to-residual write ratio in Base, and \textbf{(b, c)}~routed-expert coordinates with $\sqrt{\hat{v}} < 10^{-8}$ over $0.25$k--$90$k steps ($108$ checkpoints) in Base versus \textbf{Poisson Init}.
  }
  \label{fig:app-starvation-heatmap}
\end{figure}

\Cref{fig:app-starvation-heatmap} tracks early-layer starvation across depth and the $90{,}000$-step trajectory of $5$B pretraining. In Base, negligible attention writes across Blocks~$1$--$19$ early in training (\Cref{fig:app-starvation-heatmap}a) drive Adam's root second moment $\sqrt{\hat{v}}$ below $\epsilon = 10^{-8}$~\citep{kingma2015adam}, stalling updates across $74.3\%$ of shallow routed-expert coordinates by step~$20$k and $57.5\%$ at step~$90$k ($35.3\%$ across all $31$ MoE blocks; \Cref{fig:app-starvation-heatmap}b). Once these updates stall, decoupled weight decay~\citep{kosson2024rotational} pulls Block~$1$'s median routed-expert Frobenius norm down from its peak of $1.57\times$ initialization at step~$7$k to $1.23\times$ at step~$20$k and $0.62\times$ at step~$90$k. Across the full Blocks~$1$--$19$ span, this decay leaves $17$ of $19$ blocks below initialization, with median norms spanning $0.43$--$1.27\times$. Starvation is not confined to sparse routing: although Base's dense shared experts remain $\le 0.017\%$ stalled through step~$20$k, late cosine learning-rate decay eventually stalls $58.1\%$--$78.9\%$ of shared-expert coordinates in Base's Blocks~$1$--$4$ ($8.7\%$ across all $31$ MoE blocks), showing that even dense early FFNs lose gradient signal when upstream attention remains dormant. By contrast, \textbf{Poisson Init} holds routed-expert coordinates below the $10^{-8}$ floor to a mean of $0.78\%$ across all $108$ checkpoints ($0.9\%$ final; \Cref{fig:app-starvation-heatmap}c) and keeps shared-expert stalling at $0.0\%$ across all $31$ MoE blocks.

\newpage

\section{Head Adaptation, Ablations, and Layerwise Dynamics}
\label{app:ablations}
\label{app:mid-sweeps}

\subsection{Attention Head Adaptation}
\label{app:head-adaptation}

\begin{figure}[!htbp]
  \centering
  \includegraphics[width=0.68\textwidth]{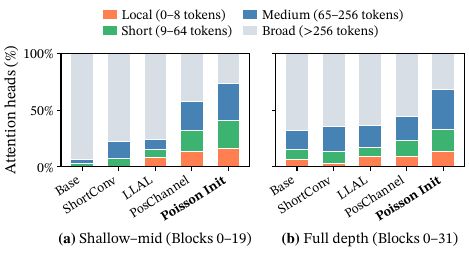}
  \caption{
    Attention-head lookback scale distribution at step~$20$k ($5$B MoE) across Blocks~$0$--$19$ ($320$ heads, \textbf{a}) and Blocks~$0$--$31$ ($512$ heads, \textbf{b}), binned by empirical median lookback distance ($50\%$ cumulative attention weight).
  }
  \label{fig:head-lookback}
\end{figure}

Because Poisson Init prescribes positional windows only at step zero, \Cref{fig:head-lookback} and \Cref{tab:head-specialization} test whether the $512$ attention heads remain locked in fixed positional filters or adapt to content. At step~$500$, Poisson Init still reflects its step-zero windows ($\bar{\mathcal{H}} = 0.67$, with $144$ wide near-uniform heads). By step~$6{,}000$, near-uniform heads drop to $0$ (vs.\ $30$ remaining at step~$20{,}000$ in LLAL), while mean entropy falls to $0.53$ and reaches $0.49$ with $375$ focused heads by step~$20{,}000$, outperforming all baselines ($\bar{\mathcal{H}} = 0.54$--$0.61$ and $220$--$292$ focused heads). Even as heads become content-selective, shallow-to-middle Blocks~$0$--$19$ retain balanced multi-scale coverage at step~$20{,}000$ ($16\%$ local, $25\%$ short, $33\%$ medium, and $27\%$ broad heads under Poisson Init, whereas Base, ShortConv, and LLAL leave $76\%$--$94\%$ of heads above $256$ tokens). Across head indices $h = 0,\dots,15$, block-median lookbacks continue to span $2.0$ to $501$ tokens, shifting within-block scale correlation $r$ only from $+0.99$ at step~$500$ to $+0.71$ at step~$20{,}000$, whereas all four baselines show no head-index ordering ($r \in [-0.03, +0.02]$).

\begin{table}[!htbp]
  \caption{
    Specialization across all $512$ attention heads ($32 \times 16$) in the $5$B sparse MoE.
    \textbf{Entropy} is mean normalized attention entropy $\bar{\mathcal{H}} \in [0, 1]$; \textbf{Focused} and \textbf{Uniform} count heads $(l, h)$ with $\mathcal{H}_{l,h} < 0.6$ and $\mathcal{H}_{l,h} > 0.9$; \textbf{Scale $r$} is block-averaged Spearman correlation between head index $h$ and median lookback distance.
    Bold marks the best step-$20$k value per column.
  }
  \label{tab:head-specialization}
  \vskip 0.08in
  \centering
  \begingroup
  \small
  \setlength{\tabcolsep}{4pt}
  \begin{tabular*}{0.76\textwidth}{@{\extracolsep{\fill}}l*{5}{r}@{}}
    \toprule
    & & \multicolumn{3}{c}{\textbf{Content Selectivity}} & \textbf{Multi-Scale} \\
    \cmidrule(lr){3-5} \cmidrule(l){6-6}
    \textbf{Method} & \textbf{Step} & \textbf{Entropy} $\downarrow$ & \textbf{Focused} $\uparrow$ & \textbf{Uniform} $\downarrow$ & \textbf{Scale $r$} $\uparrow$ \\
    \midrule
    Base & $20$k & $0.59$ & $220$ & $\mathbf{0}$ & $-0.02$ \\
    ShortConv & $20$k & $0.61$ & $227$ & $1$ & $-0.03$ \\
    LLAL & $20$k & $0.57$ & $289$ & $30$ & $+0.01$ \\
    PosChannel & $20$k & $0.54$ & $292$ & $\mathbf{0}$ & $+0.02$ \\
    \midrule
    Poisson Init & $0.5$k & $0.67$ & $192$ & $144$ & $+0.99$ \\
    Poisson Init & $6$k & $0.53$ & $322$ & $0$ & $+0.84$ \\
    \textbf{Poisson Init} & $\mathbf{20}$\textbf{k} & $\mathbf{0.49}$ & $\mathbf{375}$ & $\mathbf{0}$ & $\mathbf{+0.71}$ \\
    \bottomrule
  \end{tabular*}
  \endgroup
\end{table}

\begin{figure}[!htbp]
  \centering
  \includegraphics[width=0.86\textwidth]{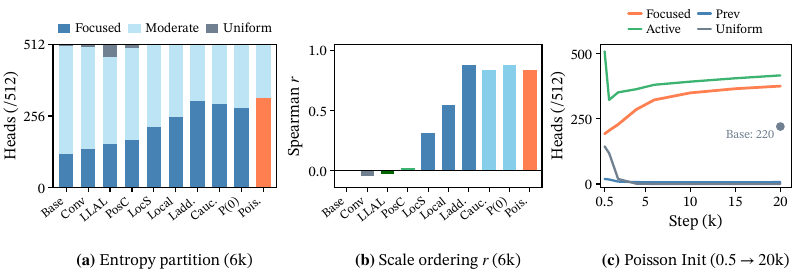}
  \caption{
    Head specialization across all $512$ attention heads: \textbf{(a)}~step-$6$k entropy partition (Cauc.: Cauchy Init; P($0$): Poisson ($W_o = 0$)$^\dagger$), \textbf{(b)}~step-$6$k within-block scale correlation $r$, and \textbf{(c)}~head adaptation from step~$500$ to $20$k under \textbf{Poisson Init}.
  }
  \label{fig:app-heads-full}
  \label{tab:heads-full}
\end{figure}

\begin{figure}[!htbp]
  \centering
  \includegraphics[width=0.86\textwidth]{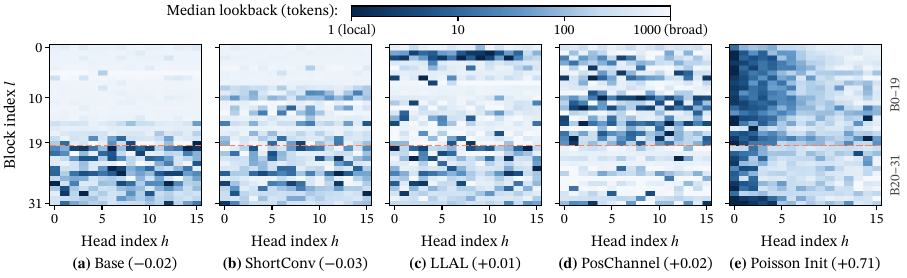}
  \caption{
    Empirical median lookback distance across all $512$ attention heads ($32\text{ blocks} \times 16\text{ heads}$) at step~$20{,}000$ under $\epsilon = 10^{-8}$ (dashed line separates Blocks~$0$--$19$ from Blocks~$20$--$31$; parentheses report block-mean Spearman rank correlation $r$ with head index $h$).
  }
  \label{fig:app-head-map-512}
\end{figure}

\paragraph{Extended $512$-head specialization and adaptation.}
\Cref{fig:app-heads-full} extends \Cref{tab:head-specialization} across all $10$ methods at step~$6$k and tracks Poisson Init from step~$500$ to $20{,}000$, while \Cref{fig:app-head-map-512} resolves step-$20$k empirical median lookbacks across every individual head ($32 \times 16$) for all five main runs.
At step~$6$k, non-prior baselines show near-zero scale correlation ($r \in [-0.04, +0.02]$, $121$--$169$ focused heads, with $46$ uniform heads in LLAL), whereas full-depth multi-scale priors already focus $283$--$322$ heads with $r \in [+0.84, +0.88]$ (\Cref{fig:app-heads-full}a,b).
At step~$20$k (\Cref{fig:app-head-map-512}), Base and ShortConv leave shallow-to-middle Blocks~$0$--$19$ largely devoid of local heads, LLAL crowds local heads into Blocks~$1$--$2$, and PosChannel forms unordered local heads in Blocks~$3$--$19$ while leaving uninitialized Blocks~$20$--$31$ diffuse.
By contrast, \textbf{Poisson Init} maintains a smooth local-to-broad gradient across all $32$ blocks, with sharp heads $h = 0, 1$ still placing plurality weight on $\Delta = 1$ in $29/32$ and $26/32$ blocks (vs.\ $6/32$ and $4/32$ in Base).
At step~$90{,}000$, this specialization persists: \textbf{Poisson Init} retains the lowest block-mean attention entropy ($0.485$, vs.\ $0.516$--$0.601$ across baselines) and broadest previous-token head coverage ($14/32$ blocks with $\max_h \bar{p}_{l,h}(1) \ge 0.30$, vs.\ $3$--$10$ in baselines) while holding attention-sink heads ($>50\%$ mean weight on token~$0$) to $5.0$ across all $512$ heads ($1.0\%$, vs.\ $62.8$ or $12.3\%$ in PosChannel, including $54.0$ in Blocks~$20$--$31$).

\subsection{Ablation Studies}
\label{app:ablations-5b}
\label{sec:ablations}

\paragraph{Effect of AdamW $\epsilon$ on routed experts.}
Because sparse top-$k$ routing dilutes routed-expert gradient moments relative to dense parameters (\Cref{app:eps-scaling}), \Cref{tab:ablations-5b} compares default Poisson Init against lowering routed-expert AdamW $\epsilon$ by $25\times$ ($+$~Scaled expert $\epsilon$, $\epsilon_{\mathrm{expert}} \approx 3.9 \times 10^{-10}$). Across $20{,}000$ steps, both runs sustain all $31/31$ active attention and routed-expert layers, hold stalled parameters to $0.3\%$ in attention and $1.1\%$ vs.\ $1.0\%$ in routed experts, and reach matching validation losses ($2.6953$ vs.\ $2.6948$, within run-to-run variation; \Cref{app:rerun-drift}), confirming that step-zero multi-scale context rather than $\epsilon$ scaling drives the pretraining gain.

\begin{table}[!htbp]
  \caption{
    Step-$20$k ablations on the $5$B MoE for routed-expert $\epsilon$ scaling ($\epsilon_{\mathrm{expert}} \approx 3.9 \times 10^{-10}$) and zeroed $W_o$ versus $\gamma_h \bar{W}_o$ (shaded: default \textbf{Poisson Init}).
    \textbf{Active Attn.}: MoE blocks with $\Delta\mathcal{L} \ge 0.005$~nats; \textbf{Experts Stalled}: routed-expert parameters with $\sqrt{\hat{v}} < 10^{-8}$ (\%); \textbf{B1--6 $\Delta\mathcal{L}$}: joint B1--6 expert-masking loss rise (nats).
  }
  \label{tab:ablations-5b}
  \vskip 0.08in
  \centering
  \begingroup
  \small
  \definecolor{defaultrow}{HTML}{F2F4F7}
  \sbox0{%
    \setlength{\tabcolsep}{0pt}%
    \begin{tabular}{@{}lrrrr@{}}
      \textbf{Variant} & \shortstack[r]{\textbf{Val.}\\\textbf{Loss} $\downarrow$} & \shortstack[r]{\textbf{Active}\\\textbf{Attn.} $\uparrow$} & \shortstack[r]{\textbf{Experts}\\\textbf{Stalled (\%)} $\downarrow$} & \shortstack[r]{\textbf{B1--6}\\\textbf{$\Delta\mathcal{L}$} $\uparrow$} \\
      Base & $2.7804$ & $14/31$ & $45.6$ & $+0.34$ \\
      \textbf{Poisson Init} & $2.6953$ & $31/31$ & $1.1$ & $+0.79$ \\
      \hspace{0.45em}$+$ Scaled expert $\epsilon$ & $2.6948$ & $31/31$ & $1.0$ & $+0.85$ \\
      \hspace{0.45em}$+$ Scaled expert $\epsilon$, zeroed $W_o$ & $2.7028$ & $26/31$ & $2.6$ & $+0.74$ \\
    \end{tabular}%
  }%
  \setlength{\tabcolsep}{\dimexpr(0.76\textwidth-\wd0)/10\relax}%
  \begin{tabular}{lrrrr}
    \toprule
    \textbf{Variant} & \shortstack[r]{\textbf{Val.}\\\textbf{Loss} $\downarrow$} & \shortstack[r]{\textbf{Active}\\\textbf{Attn.} $\uparrow$} & \shortstack[r]{\textbf{Experts}\\\textbf{Stalled (\%)} $\downarrow$} & \shortstack[r]{\textbf{B1--6}\\\textbf{$\Delta\mathcal{L}$} $\uparrow$} \\
    \midrule
    Base & $2.7804$ & $14/31$ & $45.6$ & $+0.34$ \\
    \addlinespace[1.5pt]
    \rowcolor{defaultrow}
    \rule{0pt}{2.25ex}\textbf{Poisson Init} & $2.6953$ & $31/31$ & $1.1$ & $+0.79$ \\[1.5pt]
    \specialrule{\lightrulewidth}{0pt}{2.5pt}
    \hspace{0.45em}$+$ Scaled expert $\epsilon$ & $2.6948$ & $31/31$ & $1.0$ & $+0.85$ \\
    \hspace{0.45em}$+$ Scaled expert $\epsilon$, zeroed $W_o$ & $2.7028$ & $26/31$ & $2.6$ & $+0.74$ \\
    \bottomrule
  \end{tabular}
  \endgroup
\end{table}

\paragraph{Rescaling the output projection $W_o$.}
Holding scaled expert $\epsilon$ fixed in \Cref{tab:ablations-5b} (bottom two rows), variance-matched rescaling $\gamma_h \bar{W}_o$ improves over zeroed $W_o = 0$ by $0.0054$~nats at step~$6$k and widens its advantage to $0.0080$~nats by step~$20$k. Muting step-zero context with $W_o = 0$ weakens Blocks~$3$--$10$ attention ($0.42$ vs.\ $0.58$~nats at step~$20$k), drops active attention blocks from $31$ to $26$, lowers joint Blocks~$1$--$6$ expert contribution, and more than doubles stalled routed-expert parameters. Attaching LLAL to zeroed-$W_o$ priors still suppresses Blocks~$3$--$10$ attention and falls short of standalone Poisson Init (\Cref{app:orth-hybrids}).

\subsection{Optimizer \texorpdfstring{$\epsilon$}{Epsilon} Scaling Analysis}
\label{app:eps-scaling}

\begin{figure}[!htbp]
  \centering
  \includegraphics[width=0.76\textwidth]{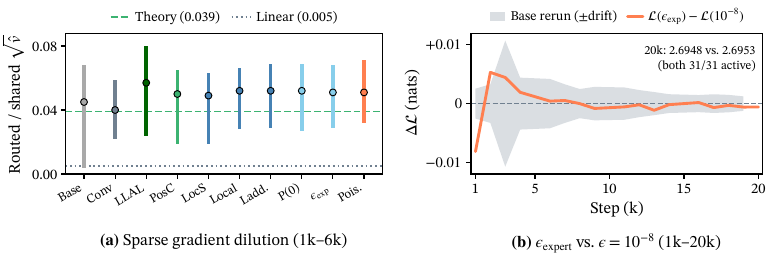}
  \caption{
    Optimizer $\epsilon$ analysis in $5$B pretraining: \textbf{(a)}~routed-to-shared $\sqrt{\hat{v}}$ ratios across MoE layers (median and $5$th--$95$th percentiles) versus \Cref{eq:app-eps-ratio}, and \textbf{(b)}~validation loss gap between $\epsilon_{\mathrm{expert}}$ and standard $\epsilon = 10^{-8}$ over $20$k steps relative to Base rerun drift (gray).
  }
  \label{fig:app-eps-control}
  \label{tab:eps-control}
\end{figure}

Under fine-grained top-$k$ routing~\citep{abnar2025parameters,muennighoff2025olmoe}, an always-active shared expert averages stochastic per-token gradients of variance $\sigma_g^2$ across all $N_{\mathrm{tok}}$ batch tokens ($\operatorname{RMS} \propto \sigma_g / \sqrt{N_{\mathrm{tok}}}$).
By contrast, a balanced routed expert $i$ receives $n_i \approx (k / E) N_{\mathrm{tok}}$ tokens with mean gate weight $s_r / k$, giving batch gradient $\nabla_{\mathrm{expert},i}\mathcal{L} \approx N_{\mathrm{tok}}^{-1}\sum_{t \in \mathcal{S}_i} (s_r / k)\,g_t$.
When mini-batch gradients are noise-dominated, sum variance scales linearly with $n_i$, so routed-expert gradient RMS shrinks with the \emph{square root} of token share~\citep{malladi2022sdes}:
\begin{equation}
\label{eq:app-eps-ratio}
\frac{\operatorname{RMS}(\nabla_{\mathrm{expert}}\mathcal{L})}{\operatorname{RMS}(\nabla_{\mathrm{shared}}\mathcal{L})}
\approx \sqrt{\frac{k}{E}}\,\frac{s_r}{k}
= \frac{s_r}{\sqrt{k E}}\,,
\qquad
\epsilon_{\mathrm{expert}} = \epsilon\,\frac{s_r}{\sqrt{k E}}\,.
\end{equation}
For our $5$B model ($k = 8$, $E = 512$, $s_r = 2.5$), \Cref{eq:app-eps-ratio} predicts $2.5 / 64 \approx 0.0391$ ($\epsilon_{\mathrm{expert}} \approx 3.91 \times 10^{-10}$), whereas linear token-share scaling $s_r / E = 0.0049$ underestimates empirical moments by $8\times$.
Across ten $5$B runs over steps $1$k--$6$k (\Cref{fig:app-eps-control}a), empirical median routed-to-shared $\sqrt{\hat{v}}$ ratios sit at $0.040$--$0.057$, dropping to $0.004$ at the $5$th percentile only in Base's starved shallow blocks.

Complementing \Cref{tab:ablations-5b}, \Cref{fig:app-eps-control}b tracks $\epsilon_{\mathrm{expert}} = 3.91 \times 10^{-10}$ against standard $\epsilon = 10^{-8}$ across all $14$ post-warmup checkpoints from step~$3$k through $19$k: $\mathcal{L}(\epsilon_{\mathrm{expert}}) - \mathcal{L}(10^{-8})$ stays strictly inside the duplicate-Base rerun drift band, and reaches $-0.0005$~nats at step~$20$k.

\subsection{Interaction with Early-Layer Auxiliary Loss}
\label{app:orth-hybrids}

\begin{figure}[!htbp]
  \centering
  \includegraphics[width=0.86\textwidth]{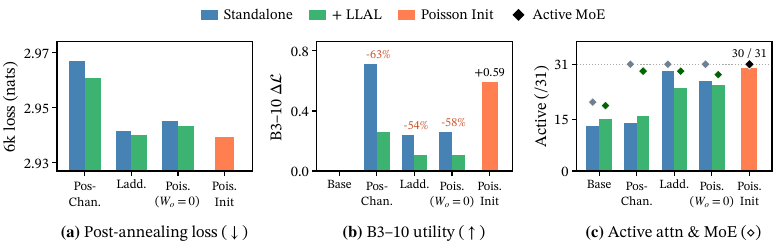}
  \caption{
    Standalone positional parameterizations versus LLAL hybrids at step~$6$k: \textbf{(a)}~post-annealing validation loss, \textbf{(b)}~joint Blocks~$3$--$10$ attention utility (red labels show relative change with LLAL), and \textbf{(c)}~active attention and routed-expert ($\diamond$) blocks.
  }
  \label{fig:app-llal-hybrids}
  \label{tab:llal-hybrids}
\end{figure}

\Cref{fig:app-llal-hybrids} evaluates pairing positional parameterizations with LLAL ($\lambda = 0.1$, annealed over $4{,}000$ steps) through step~$6{,}000$.
Adding LLAL to PosChannel, Frequency Ladder ($+1$ shift), or Poisson ($W_o = 0$) yields no loss gain beyond run-to-run variation on the structured priors (\Cref{fig:app-llal-hybrids}a) while suppressing joint B$3$--$10$ attention utility and active layer counts (\Cref{fig:app-llal-hybrids}b,c); standalone \textbf{Poisson Init} achieves the lowest step-$6$k loss ($2.9394$, against $2.9607$, $2.9402$, and $2.9433$ for the three hybrids) without auxiliary supervision.

\subsection{Router Load Balance and Intermediate Step-\texorpdfstring{$6$k/$20$k}{6k/20k} Profiles}
\label{app:heads-load}
\label{app:attn-6k}

\begin{figure}[!htbp]
  \centering
  \includegraphics[width=0.86\textwidth]{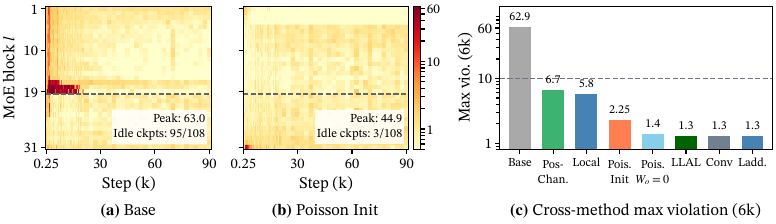}
  \caption{
    Router load-balancing dynamics in $5$B pretraining: \textbf{(a, b)}~layer-by-step maximum load violation over $90$k steps ($108$ checkpoints) in Base and \textbf{Poisson Init}, and \textbf{(c)}~cross-method maximum load violation at step~$6$k.
  }
  \label{fig:app-router-load}
  \label{tab:router-load}
\end{figure}

\paragraph{Router load balance across $90$k-step pretraining.}
\Cref{fig:app-router-load} tracks maximum expert load violation $\max_i (c_{l,i} - \bar{c}_l) / \bar{c}_l$ and idle-expert counts~\citep{fedus2022switch,zoph2022stmoe} across all $108$ checkpoints ($0.25$k--$90$k) under auxiliary-loss-free bias updates.
In Base, static shallow routing triggers persistent load spikes at the transition into context-sensitive blocks (Blocks~$18$--$19$), with worst-layer violation exceeding $10\times$ on $72/108$ checkpoints and idle experts appearing on $95/108$ checkpoints through step~$87.5$k (\Cref{fig:app-router-load}a).
Under \textbf{Poisson Init}, worst-layer violation exceeds $10\times$ on only $8/108$ checkpoints during early warmup ($3/108$ checkpoints with idle experts, all before step~$2.5$k) before subsiding across depth, sustaining zero idle experts from step~$2.5$k onward (\Cref{fig:app-router-load}b).

\begin{figure}[!htbp]
  \centering
  \includegraphics[width=0.86\textwidth]{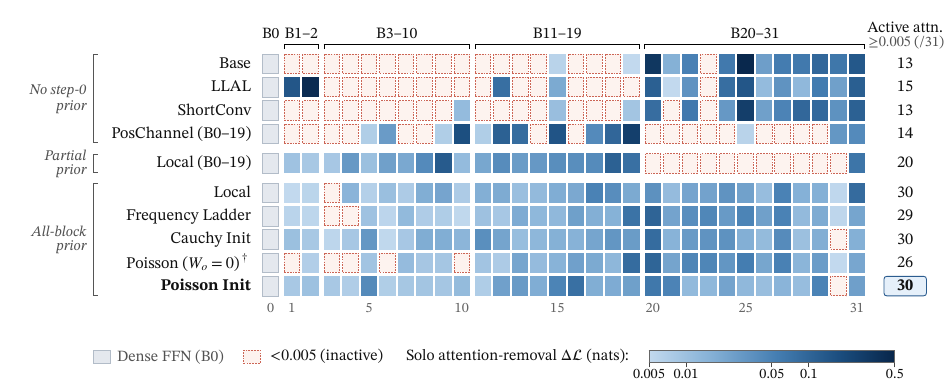}
  \caption{
    Per-block solo attention-masking loss rise $\Delta\mathcal{L}$ (nats) at step~$6$k across ten $5$B runs (unmarked: $\epsilon = 10^{-8}$; $^\dagger$: $\epsilon_{\mathrm{expert}}$; right column: active MoE blocks with $\Delta\mathcal{L} \ge 0.005$~nats).
  }
  \label{fig:app-attn-heatmap-6k}
\end{figure}

\begin{figure}[!htbp]
  \centering
  \includegraphics[width=0.86\textwidth]{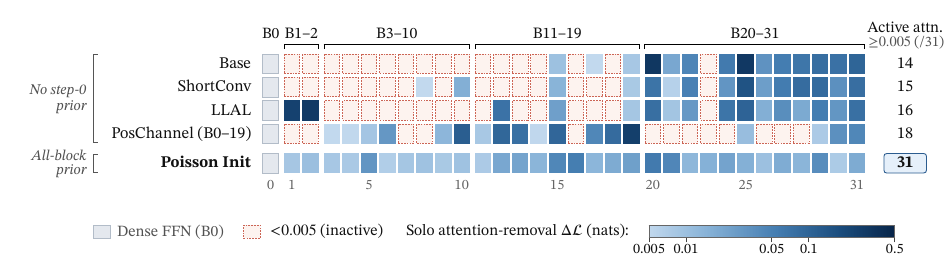}
  \caption{
    Per-block solo attention-masking loss rise $\Delta\mathcal{L}$ (nats) at step~$20$k ($5.2$B tokens) across the five main $5$B runs; the right column counts active MoE blocks ($\Delta\mathcal{L} \ge 0.005$~nats).
  }
  \label{fig:app-attn-heatmap-20k}
\end{figure}

\begin{figure}[!htbp]
  \centering
  \includegraphics[width=0.98\textwidth]{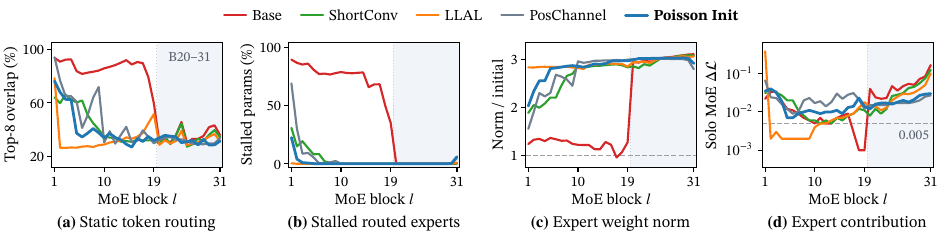}
  \caption{
    Layerwise MoE breakdown across Blocks~$1$--$31$ at step~$20$k ($5.2$B tokens; gray shading: B20--31): \textbf{(a)}~same-token top-$8$ routing overlap, \textbf{(b)}~stalled routed-expert parameters ($\sqrt{\hat{v}} < 10^{-8}$), \textbf{(c)}~median expert Frobenius norm relative to initialization, and \textbf{(d)}~solo routed-expert removal $\Delta\mathcal{L}$.
  }
  \label{fig:app-layerwise-20k}
\end{figure}

\paragraph{Intermediate step-$6$k and step-$20$k utilization profiles.}
Complementing the step-$90{,}000$ comparison in \Cref{tab:main-90k,fig:main-loss,fig:attn-small-multiples}, \Cref{fig:app-attn-heatmap-6k,fig:app-attn-heatmap-20k} resolve individual attention-removal loss increases $\Delta\mathcal{L}$ at steps~$6{,}000$ and $20{,}000$, \Cref{fig:app-layerwise-20k} shows the corresponding step-$20{,}000$ layerwise MoE breakdown across Blocks~$1$--$31$ (where Base's shallow expert norms still sit at $0.95$--$1.36\times$ initialization before decaying to $0.43$--$1.27\times$ by step~$90$k in \Cref{fig:main-loss}g), and \Cref{tab:app-20k-snapshot} records the five-method step-$20{,}000$ ($5.2$B-token) summary anchoring the $20$k-step ablations in \Cref{app:head-adaptation,app:ablations-5b,app:eps-scaling,app:rerun-drift}.
Whereas non-prior and partial-depth baselines leave shallow or uninitialized deep bands dormant at step~$6$k ($13$--$20$ active blocks) and remain capped at $14$--$18$ active attention blocks at step~$20$k (reaching only $15$--$24$ by step~$90$k), full-depth rotary priors keep $26$--$30$ of $31$ MoE blocks active already at step~$6$k ($30/31$ under Cauchy Init and \textbf{Poisson Init}), and \textbf{Poisson Init} activates all $31$ blocks from step~$10$k onward while already saving $39\%$ of tokens relative to Base at the $20$k horizon.

\begin{table}[!htbp]
  \caption{
    Intermediate step-$20$k ($5.2$B-token) pretraining and layer-utilization metrics on the $5$B sparse MoE. \textbf{Tokens Saved} is relative to Base's step-$20$k loss ($2.7804$), with \textbf{Active Layers} ($\Delta\mathcal{L} \ge 0.005$~nats) and \textbf{Stalled Params} ($\sqrt{\hat{v}} < 10^{-8}$) defined as in \Cref{tab:main-90k}. Green and yellow mark best and second-best per column, including ties.
  }
  \label{tab:app-20k-snapshot}
  \vskip 0.06in
  \centering
  \begingroup
  \small
  \setlength{\tabcolsep}{5pt}
  \begin{tabular}{l*{6}{r}}
    \toprule
    & & & \multicolumn{2}{c}{\textbf{Attention}} & \multicolumn{2}{c}{\textbf{Routed Experts}} \\
    \cmidrule(lr){4-5} \cmidrule(l){6-7}
    \textbf{Method} & \shortstack[r]{\textbf{Val.\ Loss}\\($20$k) $\downarrow$} & \shortstack[r]{\textbf{Tokens}\\\textbf{Saved} $\uparrow$} & \shortstack[r]{Active\\Layers $\uparrow$} & \shortstack[r]{Stalled\\Params (\%) $\downarrow$} & \shortstack[r]{Active\\Layers $\uparrow$} & \shortstack[r]{Stalled\\Params (\%) $\downarrow$} \\
    \midrule
    Base & 2.7804 & --- & 14 & 25.0 & \second{28} & 45.6 \\
    ShortConv & 2.7469 & 18\% & 15 & 18.7 & \best{31} & 3.2 \\
    LLAL & 2.7291 & 26\% & 16 & 10.4 & 22 & \best{0.1} \\
    PosChannel & \second{2.7197} & \second{30\%} & \second{18} & \second{5.2} & \best{31} & 4.3 \\
    \addlinespace[2pt]
    \textbf{Poisson Init} & \best{2.6953} & \best{39\%} & \best{31} & \best{0.3} & \best{31} & \second{1.1} \\
    \bottomrule
  \end{tabular}
  \endgroup
\end{table}

\subsection{Downstream Evaluation Under Shallow-Expert Masking}
\label{app:downstream-masking}

To test whether the zero-shot downstream gains (\Cref{tab:downstream-90k}, bottom) stem causally from active shallow MoE capacity rather than deeper layers alone, \Cref{tab:app-downstream-masking} evaluates each final checkpoint at inference under three conditions: \textbf{Intact} (unmodified model), \textbf{Mask B1--3}, and \textbf{Mask B1--6}. The two masked conditions zero only the routed-expert branch across the earliest shallow band (MoE Blocks~$1$--$3$) or the broader shallow span (MoE Blocks~$1$--$6$) while preserving shared experts and residual skips, isolating routed-expert task computation and separating reliance on the earliest band from broader shallow utilization.

Across the five compared methods, these two masked conditions expose five distinct utilization profiles that mirror our pretraining diagnostics (\Cref{fig:main-loss}e--h, \Cref{fig:attn-small-multiples}). In Base, shallow routed experts remain largely dispensable: \textbf{Mask B1--3} shifts eight-task mean accuracy by $-0.8$ points, and even \textbf{Mask B1--6} lowers it by only $1.4$ points ($52.8\%$ to $51.4\%$), with minimal changes on HellaSwag ($49.3\%$ to $47.4\%$), PIQA ($70.8\%$ to $69.4\%$), SciQ ($77.9\%$ to $77.6\%$), and WinoGrande ($55.0\%$ to $55.5\%$). ShortConv partially remedies this underutilization through local three-token mixing ($-2.2$ mean points on B1--3 and $-8.3$ on B1--6), yet without early multi-scale attention its intact mean accuracy reaches only $53.9\%$. Among baselines with higher intact accuracy, LLAL front-loads downstream reliance onto the earliest blocks: a Blocks~$1$--$3$ mask alone drops mean accuracy by $4.9$ points ($55.3\%$ to $50.3\%$, below intact Base; HellaSwag $53.8\%$ to $45.2\%$) and triples LAMBADA perplexity ($19.27$ to $57.21$). Across Blocks~$4$--$6$, however, the broader mask costs only $2.1$ further mean points ($50.3\%$ to $48.3\%$), as Blocks~$2$--$9$ lie below the $0.005$-nat pretraining utility threshold. PosChannel exhibits the opposite skew in the earliest band: its muted sensitivity to \textbf{Mask B1--3} ($-1.8$ mean points, $56.2\%$ to $54.4\%$; HellaSwag $-1.0$ point; LAMBADA perplexity $19.77$ to $24.87$) mirrors its starvation relapse in Block~$1$ ($73.7\%$ stalled routed-expert parameters and $0.88\times$ median norm). By contrast, \textbf{Poisson Init} distributes functional computation across both shallow bands. Under \textbf{Mask B1--3}, mean accuracy drops by $4.1$ points ($57.0\%$ to $52.9\%$, on par with intact Base; HellaSwag $54.9\%$ to $51.6\%$). When the mask expands across Blocks~$4$--$6$, mean accuracy falls by a further $7.4$ points to $45.5\%$ ($-11.5$ points overall, with $-17.0$ points on ARC-Easy and $-11.6$ on SciQ), and LAMBADA perplexity rises from $17.88$ to $132.36$.

\begin{table}[!htbp]
  \caption{
    Zero-shot downstream evaluation on the final $90$k-step checkpoints under inference-time shallow routed-expert masking (\textbf{Intact} vs.\ zeroing routed experts in \textbf{Mask B1--3} or \textbf{Mask B1--6} while keeping shared experts and residual connections active; \textbf{Avg.} averages accuracy across all eight benchmarks).
  }
  \label{tab:app-downstream-masking}
  \vskip 0.06in
  \centering
  \begingroup
  \footnotesize
  \setlength{\tabcolsep}{3.1pt}
  \begin{tabular*}{\textwidth}{@{\extracolsep{\fill}}ll*{10}{r}@{}}
    \toprule
    & & \multicolumn{9}{c}{\textbf{Zero-Shot Accuracy (\%)} $\uparrow$} & \textbf{LAMBADA} \\
    \cmidrule(lr){3-11} \cmidrule(l){12-12}
    \textbf{Method} & \textbf{Condition} & HellaSwag & PIQA & ARC-E & ARC-C & SciQ & WinoG. & OBQA & LAMBADA & \textbf{Avg.} & PPL $\downarrow$ \\
    \midrule
    Base & Intact & 49.3 & 70.8 & 60.7 & 33.4 & 77.9 & 55.0 & 36.6 & 39.1 & 52.8 & 24.53 \\
     & Mask B1--3 & 48.7 & 70.0 & 59.8 & 32.6 & 77.4 & 54.3 & 35.8 & 38.1 & 52.1 & 29.47 \\
     & Mask B1--6 & 47.4 & 69.4 & 58.2 & 32.6 & 77.6 & 55.5 & 35.0 & 35.7 & 51.4 & 40.26 \\
    \midrule
    ShortConv & Intact & 51.9 & 71.3 & 62.0 & 34.6 & 78.2 & 55.1 & 37.4 & 40.8 & 53.9 & 22.69 \\
     & Mask B1--3 & 50.1 & 69.2 & 57.1 & 31.7 & 78.8 & 54.1 & 34.6 & 38.0 & 51.7 & 33.38 \\
     & Mask B1--6 & 42.6 & 63.7 & 49.5 & 28.5 & 73.4 & 52.6 & 29.4 & 25.4 & 45.6 & 150.18 \\
    \midrule
    LLAL & Intact & 53.8 & 71.9 & 64.1 & 36.8 & 80.4 & 55.2 & 37.6 & 42.3 & 55.3 & 19.27 \\
     & Mask B1--3 & 45.2 & 69.2 & 58.5 & 31.1 & 80.8 & 54.0 & 32.2 & 31.8 & 50.3 & 57.21 \\
     & Mask B1--6 & 42.1 & 67.3 & 55.1 & 29.7 & 78.4 & 54.4 & 30.4 & 29.0 & 48.3 & 85.95 \\
    \midrule
    PosChannel & Intact & 54.1 & 72.8 & 65.8 & 36.5 & 81.6 & 55.2 & 41.2 & 42.8 & 56.2 & 19.77 \\
     & Mask B1--3 & 53.1 & 70.6 & 61.7 & 34.3 & 80.9 & 56.4 & 37.8 & 40.4 & 54.4 & 24.87 \\
     & Mask B1--6 & 50.1 & 68.3 & 60.3 & 34.8 & 78.6 & 52.8 & 36.8 & 33.8 & 51.9 & 53.58 \\
    \midrule
    \textbf{Poisson Init} & Intact & 54.9 & 73.6 & 65.7 & 37.7 & 85.4 & 55.5 & 39.8 & 43.4 & 57.0 & 17.88 \\
     & Mask B1--3 & 51.6 & 70.3 & 60.8 & 34.8 & 82.3 & 53.4 & 33.2 & 36.8 & 52.9 & 35.67 \\
     & Mask B1--6 & 41.9 & 64.5 & 48.7 & 29.8 & 73.8 & 51.1 & 29.8 & 24.6 & 45.5 & 132.36 \\
    \bottomrule
  \end{tabular*}
  \endgroup
\end{table}

\section{Positional Learning Dynamics}
\label{app:escape-theory}

\subsection{Escape Rate Near the Positional Saddle}
\label{app:saddle-surrogate}

Decomposing block~$l$'s normalized attention input into its sequence mean and zero-mean token fluctuation, $x_{l,t} = \bar{x}_l + \delta x_{l,t}$ with $\bar{x}_l = \mathbb{E}_t[x_{l,t}]$, shows why bias-free RoPE starts at a positional stationary point.
Across rotary planes $f \in \{0, \dots, P-1\}$, linear projections decompose as $q_{l,h,f}(t) = \bar{q}_{l,h,f} + \delta q_{l,h,f}(t)$ and $k_{l,f}(t) = \bar{k}_{l,f} + \delta k_{l,f}(t)$, where $\bar{q}_{l,h,f} = W_{q,l,h,f}\bar{x}_l \in \mathbb{R}^2$ and $\bar{k}_{l,f} = W_{k,l,f}\bar{x}_l \in \mathbb{R}^2$.
After applying $R(t\theta_f)$ and $R((t-\Delta)\theta_f)$, the token-shared positional score depends solely on $(\bar{q}_{l,h}, \bar{k}_l)$:
\begin{equation*}
s_{l,h}(\Delta)
= \frac{1}{\sqrt{d_{\mathrm{qk}}}} \sum_{f=0}^{P-1} \bigl\langle R(t\theta_f)\bar{q}_{l,h,f},\, R((t-\Delta)\theta_f)\bar{k}_{l,f} \bigr\rangle
= \frac{1}{\sqrt{d_{\mathrm{qk}}}} \sum_{f=0}^{P-1} \bigl\langle \bar{q}_{l,h,f},\, R(-\theta_f\Delta)\bar{k}_{l,f} \bigr\rangle\,.
\end{equation*}
Its partial gradients $\nabla_{\bar{q}_{l,h,f}} s_{l,h}(\Delta) = d_{\mathrm{qk}}^{-1/2} R(-\theta_f\Delta)\bar{k}_{l,f}$ and $\nabla_{\bar{k}_{l,f}} s_{l,h}(\Delta) = d_{\mathrm{qk}}^{-1/2} R(\theta_f\Delta)\bar{q}_{l,h,f}$ vanish identically at $(\bar{q}_{l,h}, \bar{k}_l) = (0, 0)$, whereas the off-diagonal Hessian block $d_{\mathrm{qk}}^{-1/2} R(-\theta_f\Delta)$ is non-zero, making $(0, 0)$ a bilinear saddle point.

To analyze escape speed from small random alignment near this origin, consider a continuous-time gradient-flow surrogate along a symmetric query--key mode $b_l(s) \in \mathbb{R}$ over $T \ge 2$ visible keys indexed by $j = \Delta + 1 \in \{1, \dots, T\}$.
Assigning log-distance logits $-\alpha_l \ln j$ yields softmax weights $p_j(\alpha_l) = Z(\alpha_l)^{-1} j^{-\alpha_l}$ with $Z(\alpha_l) = \sum_{j=1}^{T} j^{-\alpha_l}$, where $\alpha_l = \chi_l b_l^2$ captures bilinear query--key coupling ($\chi_l > 0$ proportional to shared-input energy $\|\bar{x}_l\|_2^2$) under near-query utility $\mathcal{U}_l(b_l) = g_l\, p_1(\alpha_l)$ ($g_l > 0$).

\begin{proposition}
\label{prop:saddle-escape}
For every integer $T \ge 2$ and constants $\chi_l, g_l > 0$, under the gradient flow $\dot{b}_l = \partial \mathcal{U}_l / \partial b_l$ for $\mathcal{U}_l(b_l) = g_l\, p_1(\chi_l b_l^2)$, the origin $b_l = 0$ is a stationary point with uniform attention $p_j(0) = 1/T$. Near $\alpha_l = \chi_l b_l^2 \to 0^+$, the alignment satisfies $\dot{\alpha}_l = r_l\,\alpha_l + O(\alpha_l^2)$ with growth rate
\begin{equation}
\label{eq:app-saddle-rate}
r_l = 4\chi_l g_l \frac{\overline{\ln}\,T}{T}\,,
\qquad
\overline{\ln}\,T = \frac{1}{T}\sum_{j=1}^{T} \ln j = \ln T - 1 + O\!\Bigl(\frac{\ln T}{T}\Bigr)\,,
\end{equation}
and the linearized escape time from $0 < \alpha_0 < \alpha_\star \ll 1$ is $n_l^\star = r_l^{-1}\ln(\alpha_\star / \alpha_0)$.
\end{proposition}

\begin{proof}\allowdisplaybreaks
Differentiating $Z(\alpha_l) = \sum_{j=1}^{T} \exp(-\alpha_l \ln j)$ with respect to $\alpha_l$ yields $Z'(\alpha_l) = -\sum_{j=1}^{T} (\ln j)\, j^{-\alpha_l}$, so at uniformity ($\alpha_l = 0$) we have $Z(0) = T$ and $Z'(0) = -\sum_{j=1}^{T} \ln j = -T\,\overline{\ln}\,T$.
Since $p_1(\alpha_l) = Z(\alpha_l)^{-1}$ and $Z''(0) = \sum_{j=1}^{T} (\ln j)^2 < \infty$ for fixed~$T$, differentiating and evaluating at $\alpha_l = 0$ gives
\begin{align*}
\frac{\partial p_1(\alpha_l)}{\partial \alpha_l}
&= -\frac{Z'(\alpha_l)}{Z(\alpha_l)^2}\,,
&
\left.\frac{\partial p_1(\alpha_l)}{\partial \alpha_l}\right|_{\alpha_l = 0}
&= -\frac{Z'(0)}{Z(0)^2}
 = \frac{T\,\overline{\ln}\,T}{T^2}
 = \frac{\overline{\ln}\,T}{T}\,.
\end{align*}
(Targeting $\Delta = 1$, i.e., $j = 2$ with $p_2(\alpha_l) = 2^{-\alpha_l} Z(\alpha_l)^{-1}$, gives $\partial p_2 / \partial \alpha_l\big|_{\alpha_l=0} = (\overline{\ln}\,T - \ln 2)/T > 0$ for $T \ge 4$, with identical $\Theta(\ln T / T)$ scaling.)
Applying the chain rule to $\mathcal{U}_l(b_l) = g_l\, p_1(\chi_l b_l^2)$ produces
\begin{equation*}
\dot{b}_l
= \frac{\partial \mathcal{U}_l}{\partial b_l}
= g_l \frac{\partial p_1(\alpha_l)}{\partial \alpha_l} \frac{\partial (\chi_l b_l^2)}{\partial b_l}
= 2\chi_l g_l b_l \left(-\frac{Z'(\alpha_l)}{Z(\alpha_l)^2}\right)\,,
\end{equation*}
which vanishes at $b_l = 0$. Differentiating $\alpha_l(s) = \chi_l b_l(s)^2$ along this flow gives
\begin{align*}
\dot{\alpha}_l
&= 2\chi_l b_l \dot{b}_l \\
&= 4\chi_l^2 g_l b_l^2 \left(-\frac{Z'(\alpha_l)}{Z(\alpha_l)^2}\right) \\
&= 4\chi_l g_l \alpha_l \left[\frac{\overline{\ln}\,T}{T} + O(\alpha_l)\right] \\
&= r_l\,\alpha_l + O(\alpha_l^2)\,,
\end{align*}
establishing the first identity in \Cref{eq:app-saddle-rate}.
Because $\ln 1 = 0$ and $\ln x$ is increasing on $[1, \infty)$, we have $\int_{j-1}^{j} \ln x\,\mathrm{d}x \le \ln j$ for $j = 2, \dots, T$ and $\ln j \le \int_{j}^{j+1} \ln x\,\mathrm{d}x$ for $j = 1, \dots, T - 1$; summing these bounds and adding $\ln T$ on the right gives
\begin{align*}
T\ln T - T + 1 = \int_{1}^{T} \ln x\,\mathrm{d}x
&\;\le\; \sum_{j=1}^{T} \ln j \\
&\;\le\; \int_{1}^{T} \ln x\,\mathrm{d}x + \ln T = T\ln T - T + 1 + \ln T\,.
\end{align*}
Dividing by~$T$ yields $\overline{\ln}\,T = \ln T - 1 + O(\ln T / T)$.
Finally, integrating the linearized ODE $\dot{\alpha}_l = r_l \alpha_l$~\citep{saxe2014exact} from $\alpha_l(0) = \alpha_0$ to $\alpha_l(n_l^\star) = \alpha_\star$ gives
\begin{equation*}
\int_{\alpha_0}^{\alpha_\star} \frac{\mathrm{d}\alpha_l}{\alpha_l} = \int_{0}^{n_l^\star} r_l\,\mathrm{d}s
\qquad\Longrightarrow\qquad
n_l^\star = \frac{1}{r_l} \ln\!\Bigl(\frac{\alpha_\star}{\alpha_0}\Bigr)\,. \qedhere
\end{equation*}
\end{proof}

\Cref{prop:saddle-escape} recovers both the $(\alpha_0, T)$ escape-step scaling and the layerwise rate ordering $r_l \propto \chi_l g_l$ in \Cref{eq:mech-saddle}. Numerical integration of the exact nonlinear softmax ODE until $p_1 > 0.3$ (with $\chi_l = g_l = 1$) confirms this $(\alpha_0, T)$ scaling for the rescaled escape step $n_l^\star (\ln T / T)$: at fixed $T = 4096$, this quantity grows linearly in $\ln(1/\alpha_0)$ across $\alpha_0 \in \{10^{-2}, 10^{-4}, 10^{-6}\}$ with slope $0.281$--$0.285$ (close to $\ln T / [4(\ln T - 1)] = 0.284$), and at fixed $\alpha_0 = 10^{-4}$, it varies slowly from $2.5$ to $1.9$ across $T \in [64, 4096]$. Moreover, the layerwise rate ordering $r_l \propto \chi_l g_l$ carries over to AdamW: near the positional saddle $(\bar{q}_l, \bar{k}_l) = (0, 0)$, token-varying content gradients ($\delta q_{l,t}, \delta k_{l,t}$) remain non-vanishing and keep the second-moment estimate $\hat{v}$ of $W_{q,l}$ and $W_{k,l}$ well above $\epsilon$, so coordinate-wise normalization does not cancel the positional gradient factor $\chi_l g_l$.

\subsection{Cross-Layer Competition}
\label{app:competition-details}

While \Cref{eq:app-saddle-rate} governs a single block in isolation, blocks stacked along a shared residual stream compete to supply the same local-context signal.
Over gradient-flow time $s \ge 0$, we model block~$l$'s local-context contribution ($l \in \{0, \dots, L-1\}$) as the product of positional selectivity $u_l(s) \ge 0$ and residual readout $v_l(s) \ge 0$ under a continuously differentiable saturating objective $\mathcal{U}\bigl(\sum_{l=0}^{L-1} u_l v_l\bigr)$ with marginal utility $G(s) = \mathcal{U}'\bigl(\sum_{l=0}^{L-1} u_l(s) v_l(s)\bigr) > 0$, cumulative utility $\Gamma(s) = \int_0^s G(s')\,\mathrm{d}s'$, and block-specific coupling $\eta_l > 0$ (reflecting $\chi_l$), writing $\eta_{\max} = \max_{0 \le l' < L} \eta_{l'}$.

\begin{proposition}
\label{prop:cross-layer}
For every $L \ge 1$, couplings $\eta_0, \dots, \eta_{L-1} > 0$, and $\varepsilon > 0$, let $u_l, v_l : [0, \infty) \to [0, \infty)$ solve
\begin{equation*}
\dot{u}_l(s) = \eta_l G(s)\, v_l(s)\,,
\qquad
\dot{v}_l(s) = \eta_l G(s)\, u_l(s)\,,
\qquad
u_l(0) = v_l(0) = \varepsilon\,.
\end{equation*}
Then $u_l(s)v_l(s) = \varepsilon^2 \exp\bigl(2\eta_l \Gamma(s)\bigr)$ for all $s \ge 0$. Moreover, for any fixed $c > \varepsilon^2$, at any time $s^\star > 0$ where a fastest block ($\eta_{l^\star} = \eta_{\max}$) reaches $u_{l^\star}(s^\star)v_{l^\star}(s^\star) = c$, every slower block ($\eta_l < \eta_{\max}$) satisfies
\begin{equation*}
u_l(s^\star)v_l(s^\star)
= c^{\,\eta_l / \eta_{\max}}\, \varepsilon^{\,2(1 - \eta_l / \eta_{\max})}
\;\xrightarrow{\;\varepsilon \to 0^+\;}\; 0\,.
\end{equation*}
\end{proposition}

\begin{proof}\allowdisplaybreaks
For each block~$l$, introduce the decoupled coordinates $w_l^\pm(s) \coloneqq u_l(s) \pm v_l(s)$. Adding and subtracting the equations for $\dot{u}_l$ and $\dot{v}_l$ diagonalizes the system:
\begin{equation*}
\dot{w}_l^\pm(s)
= \dot{u}_l(s) \pm \dot{v}_l(s)
= \eta_l G(s)\bigl(v_l(s) \pm u_l(s)\bigr)
= \pm \eta_l G(s)\, w_l^\pm(s)\,.
\end{equation*}
Because $\Gamma'(s) = G(s)$ and $\Gamma(0) = 0$, integrating from $0$ to~$s$ yields the general solution
\begin{align*}
w_l^+(s) &= \bigl(u_l(0) + v_l(0)\bigr) \exp\!\bigl(\eta_l \Gamma(s)\bigr)\,,
&
w_l^-(s) &= \bigl(u_l(0) - v_l(0)\bigr) \exp\!\bigl(-\eta_l \Gamma(s)\bigr)\,,
\end{align*}
with $u_l(s) = \frac{1}{2}\bigl(w_l^+(s) + w_l^-(s)\bigr)$ and $v_l(s) = \frac{1}{2}\bigl(w_l^+(s) - w_l^-(s)\bigr)$.
Under symmetric near-saddle initialization $u_l(0) = v_l(0) = \varepsilon$~\citep{woodworth2020kernel}, we have $w_l^+(0) = 2\varepsilon$ and $w_l^-(0) = 0$, so $w_l^-(s) \equiv 0$ and
\begin{equation*}
u_l(s) = v_l(s) = \varepsilon \exp\!\bigl(\eta_l \Gamma(s)\bigr)
\qquad\Longrightarrow\qquad
u_l(s)v_l(s) = \varepsilon^2 \exp\!\bigl(2\eta_l \Gamma(s)\bigr)\,.
\end{equation*}
At any $s^\star > 0$ with $u_{l^\star}(s^\star)v_{l^\star}(s^\star) = \varepsilon^2 \exp\bigl(2\eta_{\max}\Gamma(s^\star)\bigr) = c$, solving for $\exp\bigl(2\Gamma(s^\star)\bigr)$ gives
\begin{equation*}
\exp\!\bigl(2\Gamma(s^\star)\bigr) = \Bigl(\frac{c}{\varepsilon^2}\Bigr)^{1 / \eta_{\max}}\,,
\qquad
\Gamma(s^\star) = \frac{1}{2\eta_{\max}} \ln\!\Bigl(\frac{c}{\varepsilon^2}\Bigr)\,.
\end{equation*}
Substituting this relation into $u_l(s^\star)v_l(s^\star)$ for any block with $\eta_l < \eta_{\max}$ gives
\begin{align*}
u_l(s^\star)v_l(s^\star)
&= \varepsilon^2 \Bigl[\exp\!\bigl(2\Gamma(s^\star)\bigr)\Bigr]^{\eta_l} \\
&= \varepsilon^2 \Bigl(\frac{c}{\varepsilon^2}\Bigr)^{\eta_l / \eta_{\max}} \\
&= c^{\,\eta_l / \eta_{\max}}\, \varepsilon^{\,2(1 - \eta_l / \eta_{\max})}\,,
\end{align*}
which converges to~$0$ as $\varepsilon \to 0^+$ because $2(1 - \eta_l / \eta_{\max}) > 0$.
\end{proof}

By contrast, evaluating the same general solution $w_l^\pm(s)$ from full-depth initialized selectivity $u_l(0) = u_0 > 0$ and zero initial readout $v_l(0) = 0$ yields $w_l^+(0) = w_l^-(0) = u_0$, so $u_l(s) = u_0 \cosh\bigl(\eta_l \Gamma(s)\bigr)$ and $v_l(s) = u_0 \sinh\bigl(\eta_l \Gamma(s)\bigr)$. The resulting local readout $u_l(s)v_l(s) = \frac{1}{2}u_0^2 \sinh\bigl(2\eta_l \Gamma(s)\bigr) = u_0^2 \eta_l \Gamma(s) + O\bigl(\Gamma(s)^3\bigr)$ grows linearly from step zero in every block with a bounded, non-degenerate ratio $\lim_{s \to 0^+} u_l(s)v_l(s) / \bigl(u_{l^\star}(s)v_{l^\star}(s)\bigr) = \eta_l / \eta_{\max} > 0$. Moreover, retaining variance-matched readout $v_l(0) = v_0 > 0$ ($\gamma_h \bar{W}_o$ rather than $W_o = 0$) strengthens this start further: every block delivers non-zero local context $u_0 v_0 > 0$ at step zero rather than only after $v_l(s)$ grows from zero, consistent with \Cref{tab:ablations-5b}, where $\gamma_h \bar{W}_o$ activates five more attention blocks than $W_o = 0$. Together with the uninitialized and partial-depth regimes above, this full-depth solution explains why modest differences in $\chi_l$ concentrate local head formation onto a few deep blocks in Base and why partial-depth initialization suppresses uninitialized layers, whereas full-depth initialization supports balanced readout growth across all layers.

\begin{figure}[!htbp]
  \centering
  \includegraphics[width=0.86\textwidth]{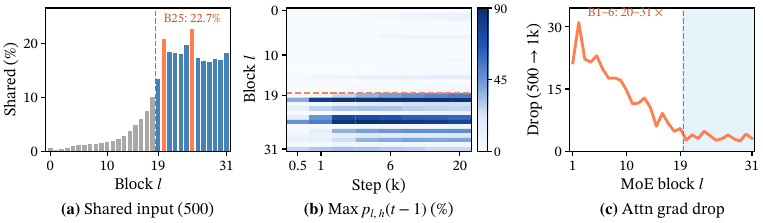}
  \caption{
    Early-step escape dynamics across all blocks in $5$B Base: \textbf{(a)}~step-$500$ shared-input energy share, \textbf{(b)}~maximum previous-token attention over $0.5$k--$20$k steps, and \textbf{(c)}~attention gradient RMS drop from step~$500$ to $1{,}000$.
  }
  \label{fig:app-early-escape}
  \label{tab:early-escape}
\end{figure}

\Cref{fig:app-early-escape} verifies this mechanism across all $32$ blocks of $5$B Base.
At step~$500$, the shared-input energy share $\|\bar{x}_l\|_2^2 / \mathbb{E}\|x_{l,t}\|_2^2$ is only $0.2\%$--$10.0\%$ across Blocks~$0$--$18$, versus $13.4\%$--$22.7\%$ across Blocks~$19$--$31$, peaking at Blocks~$25$ ($22.7\%$) and $20$ ($20.8\%$; \Cref{fig:app-early-escape}a).
Blocks~$25$ and $20$ are the exact first layers to escape uniformity, reaching $46.1\%$ and $39.1\%$ previous-token attention at step~$500$ while Blocks~$0$--$19$ stay at $\le 1.8\%$ (\Cref{fig:app-early-escape}b).
Once these deep heads sharpen by step~$1{,}000$ ($80.7\%$ at Block~$20$), attention gradient RMS drops by $19.8$--$31.1\times$ in Blocks~$1$--$6$ versus $2.4$--$4.8\times$ in Blocks~$20$--$31$ (\Cref{fig:app-early-escape}c), stranding Blocks~$0$--$18$ at $\le 14.4\%$ previous-token attention through step~$20{,}000$ (and $\le 15.6\%$ even at step~$90{,}000$).

\section{Mathematical Derivations and Implementation}
\label{app:kernels}

\subsection{Proofs of Closed-Form Properties}
\label{app:poisson-proofs}

\begin{figure}[!htbp]
  \centering
  \includegraphics[width=0.76\textwidth]{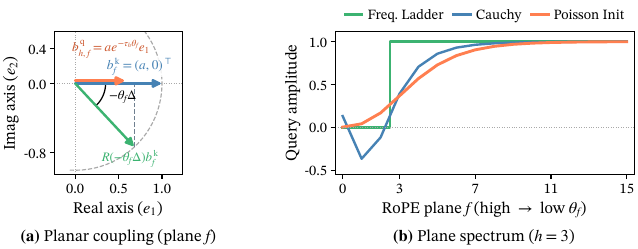}
  \caption{
    Pre-rotation RoPE bias geometry: \textbf{(a)}~planar rotation between the shared key bias and damped query bias, and \textbf{(b)}~query bias weights across the $16$ rotary planes ($h = 3$) for Frequency Ladder, Cauchy Init, and Poisson Init.
  }
  \label{fig:app-rope-geometry}
\end{figure}

We establish the rotational axis invariance of \Cref{eq:init} (\Cref{fig:app-rope-geometry}a), the Frullani integral identity behind \Cref{eq:frullani,eq:kernel}, and the unique median-lookback calibration of $\alpha = 2$ in \Cref{eq:alpha}.

\begin{lemma}
\label{lem:axis-invariance}
For arbitrary angles $\{\phi_f\}_{f=0}^{P-1} \subset [0, 2\pi)$, let $R(\phi) \in \mathrm{SO}(2)$ denote planar rotation by~$\phi$, $e_1 = (1, 0)^\top$, $a^2 = 2\sqrt{d_{\mathrm{qk}}}\ln\rho$, and $\tau_h > 0$. Setting $b^{\mathrm{k}}_f(\phi_f) = a\, R(\phi_f)e_1$ and $b^{\mathrm{q}}_{h,f}(\phi_f) = e^{-\tau_h\theta_f} b^{\mathrm{k}}_f(\phi_f)$ on each rotary plane $f \in \{0, \dots, P-1\}$ yields the positional logit $s_h(\Delta) = 2\ln\rho \sum_{f=0}^{P-1} e^{-\tau_h\theta_f}\cos(\theta_f\Delta)$ (\Cref{eq:logit-poisson}) independently of $\{\phi_f\}_{f=0}^{P-1}$. Moreover, under i.i.d.\ $\mathcal{N}(0, \sigma^2)$ initialization of $W_q$ and $W_k$, for any deterministic input sequence $\{x_t\}_{t=1}^{T}$, the joint law of $\{\ell_h(t, \Delta)\}_{h, t, \Delta}$ in \Cref{eq:logit-split} is invariant to $\{\phi_f\}_{f=0}^{P-1}$.
\end{lemma}

\begin{proof}\allowdisplaybreaks
Subtracting the bias-free logit $\ell^0_h(t, \Delta)$ from $\ell_h(t, \Delta)$ retains only the $P$ rotary planes carrying the pre-rotation biases (\Cref{eq:bias}). Using $R(t\theta_f)^\top R((t-\Delta)\theta_f) = R(-\theta_f\Delta)$ gives
\begin{align*}
\ell_h(t, \Delta) - \ell^0_h(t, \Delta)
&= \frac{1}{\sqrt{d_{\mathrm{qk}}}} \sum_{f=0}^{P-1} \Bigl(
   \bigl\langle q_{h,f}(t),\, R(-\theta_f\Delta)\, b^{\mathrm{k}}_f(\phi_f) \bigr\rangle
   + \bigl\langle b^{\mathrm{q}}_{h,f}(\phi_f),\, R(-\theta_f\Delta)\, k_{h,f}(t-\Delta) \bigr\rangle \\
&\qquad\qquad\qquad\quad
   + \bigl\langle b^{\mathrm{q}}_{h,f}(\phi_f),\, R(-\theta_f\Delta)\, b^{\mathrm{k}}_f(\phi_f) \bigr\rangle
\Bigr) \\
&= c_h(t, \Delta) + s_h(\Delta)\,.
\end{align*}
Because planar rotations in $\mathrm{SO}(2)$ commute and satisfy $R(\phi_f)^\top R(\phi_f) = I_2$, the positional term simplifies to
\begin{align*}
s_h(\Delta)
&= \frac{a^2}{\sqrt{d_{\mathrm{qk}}}} \sum_{f=0}^{P-1} e^{-\tau_h\theta_f} \bigl\langle R(\phi_f)e_1,\, R(-\theta_f\Delta) R(\phi_f)e_1 \bigr\rangle \\
&= 2\ln\rho \sum_{f=0}^{P-1} e^{-\tau_h\theta_f} \bigl\langle e_1,\, R(\phi_f)^\top R(\phi_f) R(-\theta_f\Delta)e_1 \bigr\rangle \\
&= 2\ln\rho \sum_{f=0}^{P-1} e^{-\tau_h\theta_f} \bigl\langle (1, 0)^\top,\, (\cos(\theta_f\Delta), -\sin(\theta_f\Delta))^\top \bigr\rangle \\
&= 2\ln\rho \sum_{f=0}^{P-1} e^{-\tau_h\theta_f} \cos(\theta_f\Delta)\,,
\end{align*}
independently of $\{\phi_f\}$. Next, let $W_{q,h,f}, W_{k,g(h),f} \in \mathbb{R}^{2 \times d}$ denote the distinct $2$-row projection slices generating $q_{h,f}(t) = W_{q,h,f} x_t$ and $k_{h,f}(t) = W_{k,g(h),f} x_t$ across query heads~$h$ and key groups $g \in \{1, \dots, G\}$ ($G = H$ in MHA, $1 < G < H$ in GQA, and $G = 1$ in MLA). Left-multiplying independent i.i.d.\ $\mathcal{N}(0, \sigma^2)$ slices by $R(\phi_f)^\top \in \mathrm{SO}(2)$ preserves their joint law:
\begin{equation*}
\bigl\{ R(\phi_f)^\top W_{q,h,f},\; R(\phi_f)^\top W_{k,g,f} \bigr\}_{h, g, f}
\;\stackrel{d}{=}\;
\bigl\{ W_{q,h,f},\; W_{k,g,f} \bigr\}_{h, g, f}\,.
\end{equation*}
Setting $\hat{q}_{h,f}(t) \coloneqq R(\phi_f)^\top q_{h,f}(t)$ and $\hat{k}_{h,f}(t) \coloneqq R(\phi_f)^\top k_{h,f}(t)$, commutativity $R(\phi_f)^\top R(-\theta_f\Delta) = R(-\theta_f\Delta) R(\phi_f)^\top$ gives simultaneously for all $(h, f, t, \Delta)$:
\begin{align*}
\bigl\langle q_{h,f}(t),\, R(-\theta_f\Delta)\, k_{h,f}(t-\Delta) \bigr\rangle
&= \bigl\langle \hat{q}_{h,f}(t),\, R(-\theta_f\Delta)\, \hat{k}_{h,f}(t-\Delta) \bigr\rangle\,, \\
\bigl\langle q_{h,f}(t),\, R(-\theta_f\Delta)\, R(\phi_f)e_1 \bigr\rangle
&= \bigl\langle \hat{q}_{h,f}(t),\, R(-\theta_f\Delta)\, e_1 \bigr\rangle\,, \\
\bigl\langle R(\phi_f)e_1,\, R(-\theta_f\Delta)\, k_{h,f}(t-\Delta) \bigr\rangle
&= \bigl\langle e_1,\, R(-\theta_f\Delta)\, \hat{k}_{h,f}(t-\Delta) \bigr\rangle\,.
\end{align*}
Because any non-rotary coordinates are unaffected by $\{\phi_f\}$ and independent of $\{W_{q,h,f}, W_{k,g,f}\}$, the joint law of $\{\ell^0_h(t, \Delta), c_h(t, \Delta), \ell_h(t, \Delta)\}_{h, t, \Delta}$ coincides with that at $\phi_f \equiv 0$.
\end{proof}

\begin{proposition}
\label{prop:poisson-kernel}
For every complex pole $\zeta_h \in \mathbb{C}$ with $\operatorname{Re}\zeta_h > 0$ and every lookback $\Delta \ge 0$,
\begin{equation}
\label{eq:app-complex-frullani}
\int_0^\infty e^{-\zeta_h \theta}\,\frac{e^{i\theta\Delta} - 1}{\theta}\,\mathrm{d}\theta
= -\ln\!\Bigl(1 - \frac{i\Delta}{\zeta_h}\Bigr)\,,
\end{equation}
where $\ln$ is the principal logarithm on $\mathbb{C} \setminus (-\infty, 0]$. Specializing to $\zeta_h = \tau_h > 0$ yields \Cref{eq:frullani},
\begin{equation*}
2 \int_0^\infty e^{-\tau_h \theta}\,\frac{\cos(\theta\Delta) - 1}{\theta}\,\mathrm{d}\theta
= -\ln\!\Bigl(1 + \frac{\Delta^2}{\tau_h^2}\Bigr)\,,
\end{equation*}
whose exponential is the half-plane Poisson kernel $\tau_h^2 / (\tau_h^2 + \Delta^2) \propto \tau_h / (\tau_h^2 + \Delta^2)$ (\Cref{eq:kernel}).
\end{proposition}

\begin{proof}\allowdisplaybreaks
Both sides of \Cref{eq:app-complex-frullani} vanish at $\Delta = 0$. Fix $\Delta > 0$; for every $\theta > 0$, substituting $(e^{i\theta\Delta} - 1)/\theta = i \int_0^\Delta e^{iy\theta}\,\mathrm{d}y$ rewrites the integrand as an integral over $(0, \infty) \times [0, \Delta]$. Because $\operatorname{Re}\zeta_h > 0$, the double integral is absolutely convergent:
\begin{equation*}
\int_0^\infty \!\int_0^\Delta \bigl| i\, e^{-(\zeta_h - iy)\theta} \bigr|\,\mathrm{d}y\,\mathrm{d}\theta
= \int_0^\infty \!\int_0^\Delta e^{-(\operatorname{Re}\zeta_h)\theta}\,\mathrm{d}y\,\mathrm{d}\theta
= \frac{\Delta}{\operatorname{Re}\zeta_h} < \infty\,.
\end{equation*}
Applying Fubini's theorem to interchange integration order gives
\begin{align*}
\int_0^\infty e^{-\zeta_h\theta}\,\frac{e^{i\theta\Delta} - 1}{\theta}\,\mathrm{d}\theta
&= i \int_0^\Delta \!\Bigl(\int_0^\infty e^{-(\zeta_h - iy)\theta}\,\mathrm{d}\theta\Bigr)\,\mathrm{d}y \\
&= i \int_0^\Delta \frac{\mathrm{d}y}{\zeta_h - iy} \\
&= \int_0^{i\Delta} \frac{\mathrm{d}z}{\zeta_h - z} \\
&= -\ln\!\Bigl(1 - \frac{i\Delta}{\zeta_h}\Bigr)\,,
\end{align*}
where along $y \in (0, \Delta]$ the argument $w(y) = 1 - iy/\zeta_h$ satisfies $\operatorname{Im} w(y) = -y\,(\operatorname{Re}\zeta_h)/|\zeta_h|^2 < 0$ (and $w(0) = 1 > 0$), staying strictly off the branch cut $(-\infty, 0]$ of the principal logarithm.
Setting $\zeta_h = \tau_h > 0$ and taking twice the real part via $\operatorname{Re}\ln w = \ln|w|$ yields
\begin{align*}
2 \int_0^\infty e^{-\tau_h\theta}\,\frac{\cos(\theta\Delta) - 1}{\theta}\,\mathrm{d}\theta
&= 2 \operatorname{Re}\!\left[ -\ln\!\Bigl(1 - \frac{i\Delta}{\tau_h}\Bigr) \right] \\
&= -2 \ln \Bigl| 1 - \frac{i\Delta}{\tau_h} \Bigr| \\
&= -2 \ln \sqrt{1 + \frac{\Delta^2}{\tau_h^2}} \\
&= -\ln\!\Bigl(1 + \frac{\Delta^2}{\tau_h^2}\Bigr)\,,
\end{align*}
and exponentiating yields $\bigl(1 + \Delta^2 / \tau_h^2\bigr)^{-1} = \tau_h^2 / (\tau_h^2 + \Delta^2) \propto \tau_h / (\tau_h^2 + \Delta^2)$.
\end{proof}

\begin{proposition}
\label{prop:median-calibration}
For every $\tau_h > 0$ and $\alpha > 1$, let $\bar{\kappa}_{h,\alpha}(u) = Z_{h,\alpha}^{-1}(\tau_h^2 + u^2)^{-\alpha/2}$ on $u \in [0, \infty)$ with $Z_{h,\alpha} = \int_0^\infty (\tau_h^2 + v^2)^{-\alpha/2}\,\mathrm{d}v < \infty$ (\Cref{eq:alpha}). Then
\begin{equation*}
\int_{\tau_h}^{\infty} \bar{\kappa}_{h,\alpha}(u)\,\mathrm{d}u
\;\begin{cases}
  > \tfrac{1}{2}, & \text{if } 1 < \alpha < 2\,, \\[2pt]
  = \tfrac{1}{2}, & \text{if } \alpha = 2\,, \\[2pt]
  < \tfrac{1}{2}, & \text{if } \alpha > 2\,.
\end{cases}
\end{equation*}
Thus $\alpha = 2$ is the unique normalizable exponent for which $\tau_h$ equals the median lookback distance.
\end{proposition}

\begin{proof}\allowdisplaybreaks
Substituting $u = \tau_h r$ ($\mathrm{d}u = \tau_h\,\mathrm{d}r$) gives $\int_0^T (\tau_h^2 + u^2)^{-\alpha/2}\,\mathrm{d}u = \tau_h^{1 - \alpha} \int_0^{T / \tau_h} (1 + r^2)^{-\alpha/2}\,\mathrm{d}r$.
Because $(1 + r^2)^{-\alpha/2}$ is bounded on $[0, 1]$ and satisfies $2^{-\alpha/2} r^{-\alpha} \le (1 + r^2)^{-\alpha/2} \le r^{-\alpha}$ on $[1, \infty)$, the normalizer $Z_{h,\alpha}$ converges if and only if $\alpha > 1$ (for $0 < \alpha \le 1$, any fixed window $[0, M]$ carries vanishing relative mass as $T \to \infty$).

Fix $\alpha > 1$ and split $I(\alpha) \coloneqq \int_0^\infty (1 + r^2)^{-\alpha/2}\,\mathrm{d}r = I_{\le 1}(\alpha) + I_{> 1}(\alpha)$ at $r = 1$ (corresponding to $u = \tau_h$), where $I_{\le 1}(\alpha) = \int_0^1 (1 + r^2)^{-\alpha/2}\,\mathrm{d}r$ and $I_{> 1}(\alpha) = \int_1^\infty (1 + r^2)^{-\alpha/2}\,\mathrm{d}r$.
Applying the inversion $r = 1/w$ ($\mathrm{d}r = -w^{-2}\,\mathrm{d}w$) to $I_{> 1}(\alpha)$ and relabeling $w \mapsto r$ yields
\begin{align}
\int_{1}^{\infty} (1 + r^2)^{-\alpha/2}\,\mathrm{d}r
&= \int_{0}^{1} \bigl(1 + w^{-2}\bigr)^{-\alpha/2}\, w^{-2}\,\mathrm{d}w \nonumber \\
&= \int_{0}^{1} \bigl(w^{-2}(1 + w^2)\bigr)^{-\alpha/2}\, w^{-2}\,\mathrm{d}w \nonumber \\
&= \int_{0}^{1} (1 + r^2)^{-\alpha/2}\, r^{\alpha - 2}\,\mathrm{d}r\,.
\label{eq:app-median-inv}
\end{align}
Subtracting $I_{\le 1}(\alpha)$ from \Cref{eq:app-median-inv} yields
\begin{equation*}
I_{> 1}(\alpha) - I_{\le 1}(\alpha)
= \int_0^1 (1 + r^2)^{-\alpha/2} \bigl(r^{\alpha - 2} - 1\bigr)\,\mathrm{d}r\,.
\end{equation*}
Since $(1 + r^2)^{-\alpha/2} > 0$ on $(0, 1)$, while $r^{\alpha - 2} - 1$ is strictly positive on $(0, 1)$ for $1 < \alpha < 2$, identically zero for $\alpha = 2$, and strictly negative for $\alpha > 2$, we obtain $I_{> 1}(\alpha) > I_{\le 1}(\alpha)$ for $1 < \alpha < 2$, $I_{> 1}(2) = I_{\le 1}(2)$, and $I_{> 1}(\alpha) < I_{\le 1}(\alpha)$ for $\alpha > 2$. Dividing by $I(\alpha) = I_{\le 1}(\alpha) + I_{> 1}(\alpha)$ concludes the proof.
\end{proof}

At $\alpha = 2$, substituting $u = \tau_h \tan\varphi$ ($\varphi \in [0, \pi/2)$, $\mathrm{d}u = \tau_h\sec^2\varphi\,\mathrm{d}\varphi$) gives the normalizer $Z_{h,2} = \tau_h^{-1}\int_0^{\pi/2}\mathrm{d}\varphi = \pi / (2\tau_h)$ and hence $\bar{\kappa}_h(u) \coloneqq \bar{\kappa}_{h,2}(u) = 2\tau_h / \bigl(\pi(\tau_h^2 + u^2)\bigr)$.
Under the same substitution, the continuous effective token count~\citep{kish1965survey} evaluates to $N_h^{\mathrm{cont}} \coloneqq \bigl(\int_0^\infty \bar{\kappa}_h(u)^2\,\mathrm{d}u\bigr)^{-1} = \pi\tau_h$:
\begin{align*}
\int_0^\infty \bar{\kappa}_h(u)^2\,\mathrm{d}u
&= \frac{4\tau_h^2}{\pi^2} \int_0^\infty \frac{\mathrm{d}u}{(\tau_h^2 + u^2)^2} \\
&= \frac{4\tau_h^2}{\pi^2} \int_0^{\pi/2} \frac{\tau_h \sec^2\varphi}{\tau_h^4 \sec^4\varphi}\,\mathrm{d}\varphi \\
&= \frac{4}{\pi^2 \tau_h} \int_0^{\pi/2} \cos^2\varphi\,\mathrm{d}\varphi \\
&= \frac{4}{\pi^2 \tau_h} \cdot \frac{\pi}{4} \\
&= \frac{1}{\pi\tau_h}\,.
\end{align*}
On finite sequences ($T = 4096$), evaluating the discrete effective token count $N_h$ (\Cref{eq:eff-tokens}) at $t_{\mathrm{mid}} = 2049$ instead of $1025$ or $4096$ changes $\gamma_h$ by at most $0.031$ across all heads.

\subsection{Discretization, Variance Calibration, and Multi-Hop Composition}
\label{app:discretization}

Approximating \Cref{eq:frullani} on $P$ discrete planes $\theta_f = \rho^{-f}$ ($f \in \{0, \dots, P-1\}$, $\theta_0 = 1$) introduces three small errors: a low-frequency cutoff below $\theta_{P-1}$, log-grid quadrature spacing $\ln\rho$, and a high-frequency cutoff above $\theta_0 = 1$.

\begin{lemma}
\label{lem:tail-bounds}
For every $\tau_h > 0$, $\Delta \ge 0$, and lowest rotary frequency $\theta_{P-1} \in (0, 1)$, the omitted low-frequency ($\theta < \theta_{P-1}$) and high-frequency ($\theta > 1$) tails of \Cref{eq:frullani} satisfy
\begin{align*}
0 &\;\le\; 2 \int_0^{\theta_{P-1}} e^{-\tau_h\theta}\,\frac{1 - \cos(\theta\Delta)}{\theta}\,\mathrm{d}\theta
   \;\le\; \frac{1}{2}\,\Delta^2 \theta_{P-1}^2\,, \\
0 &\;\le\; 2 \int_{1}^{\infty} e^{-\tau_h\theta}\,\frac{1 - \cos(\theta\Delta)}{\theta}\,\mathrm{d}\theta
   \;\le\; \frac{4 e^{-\tau_h}}{\tau_h}\,.
\end{align*}
\end{lemma}

\begin{proof}
Using $0 \le 1 - \cos x \le x^2 / 2$ ($x \in \mathbb{R}$) and $0 < e^{-\tau_h\theta} \le 1$ ($\theta \ge 0$) bounds the low-frequency tail by
\begin{equation*}
0
\;\le\; 2 \int_0^{\theta_{P-1}} e^{-\tau_h\theta}\,\frac{1 - \cos(\theta\Delta)}{\theta}\,\mathrm{d}\theta
\;\le\; 2 \int_0^{\theta_{P-1}} \frac{(\theta\Delta)^2 / 2}{\theta}\,\mathrm{d}\theta
 = \Delta^2 \int_0^{\theta_{P-1}} \theta\,\mathrm{d}\theta
 = \frac{1}{2}\,\Delta^2 \theta_{P-1}^2\,.
\end{equation*}
Using $0 \le 1 - \cos(\theta\Delta) \le 2$ and $1/\theta \le 1$ on $[1, \infty)$ bounds the high-frequency tail by
\begin{equation*}
0
\;\le\; 2 \int_1^\infty e^{-\tau_h\theta}\,\frac{1 - \cos(\theta\Delta)}{\theta}\,\mathrm{d}\theta
\;\le\; 4 \int_1^\infty e^{-\tau_h\theta}\,\mathrm{d}\theta
 = \frac{4 e^{-\tau_h}}{\tau_h}\,. \qedhere
\end{equation*}
\end{proof}

\begin{figure}[!htbp]
  \centering
  \includegraphics[width=0.86\textwidth]{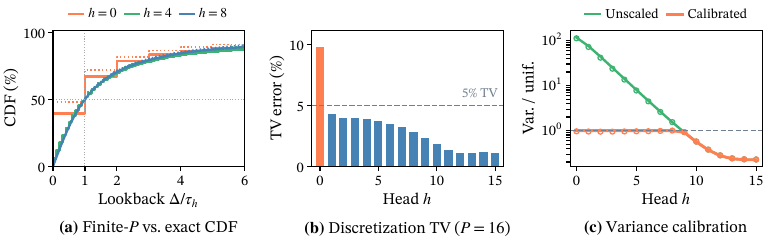}
  \caption{
    Finite-plane discretization and output variance calibration: \textbf{(a)}~step-zero cumulative lookback distributions on $P = 16$ planes versus exact kernels, \textbf{(b)}~total-variation error across all $16$ heads, and \textbf{(c)}~pooled-value variance relative to uniform attention before and after $\gamma_h$ rescaling.
  }
  \label{fig:app-math-validation}
\end{figure}

At $P = 16$ and $\theta_{\mathrm{base}} = 10^4$ ($\rho \approx 1.778$, $\theta_{15} \approx 1.78 \times 10^{-4}$), \Cref{lem:tail-bounds} bounds the omitted low-frequency tail by $\Delta^2 \theta_{P-1}^2 / 2 < 0.27$~logits even at $\Delta = 4095$, while the longest period $2\pi / \theta_{15} \approx 3.5 \times 10^4 \gg T$ prevents wrap-around aliasing and the high-frequency tail decays as $O(e^{-\tau_h}/\tau_h)$.
Combined with log-grid quadrature (\Cref{fig:app-math-validation}a,b), total-variation error at $T = 4096$ is $9.8\%$ on $h = 0$ ($\tau_0 = 1$, limited by $\theta_0 = 1$~rad/token) and $1.1\%$--$4.3\%$ across all $h \ge 1$, while wide heads $h \ge 12$ truncate smoothly at $T = 4096$ (for ultra-long-context configurations with $\theta_{\mathrm{base}} \gg T$, setting $\tau_h = \min(\theta_{\mathrm{base}}, T)^{h/H}$ keeps every head's median lookback inside $[1, T]$ without extra hyperparameters).
Relative to hard plane cutoffs in Frequency Ladder ($a^2 = 12$), smooth exponential damping places less step-zero mass on $\Delta = 0$ ($6.9\%$ vs.\ $10.6\%$) while preserving single-offset linear resolution over $\Delta \in \{1, 2, 3\}$ ($R^2 = 0.65, 0.59, 0.57$ vs.\ $0.81, 0.54, 0.54$).

We next verify that per-head output rescaling matches concentrated heads to the sequence-averaged output variance of uniform causal attention.

\begin{proposition}
\label{prop:discretization-variance}
Let token values $\{v_{h,t'}\}_{t'=1}^{T} \subset \mathbb{R}^{d_v}$ be zero-mean and mutually uncorrelated with $\mathbb{E}[v_{h,t'} v_{h,t'}^\top] = \sigma_v^2 I_{d_v}$, independent of $\bar{W}_{o,h} \in \mathbb{R}^{d \times d_v}$ whose entries are i.i.d.\ with mean~$0$ and variance~$\sigma_o^2$. For deterministic causal weights $\{p_h(\Delta; t)\}_{\Delta=0}^{t-1}$ summing to~$1$ and rescaled slice $W_{o,h} = \gamma_h \bar{W}_{o,h}$, the head output $y_{h,t} = W_{o,h} \sum_{\Delta=0}^{t-1} p_h(\Delta; t)\, v_{h, t-\Delta}$ satisfies
\begin{equation*}
\mathbb{E}\|y_{h,t}\|_2^2 = \frac{\gamma_h^2\, d\, d_v\, \sigma_o^2 \sigma_v^2}{N_h(t)}\,,
\qquad
N_h(t) = \left(\sum_{\Delta=0}^{t-1} p_h(\Delta; t)^2\right)^{-1}\,.
\end{equation*}
Consequently, setting $\gamma_h = \min\bigl\{1, \sqrt{N_h(t_{\mathrm{mid}}) / N_{\mathrm{u}}}\bigr\}$ with $N_{\mathrm{u}} = T / \sum_{t=1}^{T} t^{-1}$ (\Cref{eq:gamma}) matches $\mathbb{E}\|y_{h, t_{\mathrm{mid}}}\|_2^2$ on every head with $N_h(t_{\mathrm{mid}}) \le N_{\mathrm{u}}$ to the sequence-averaged second moment $\frac{1}{T}\sum_{t=1}^{T} \mathbb{E}\|y_{\mathrm{u}, t}\|_2^2$ of unscaled uniform causal attention ($p_{\mathrm{u}}(\Delta; t) = 1/t$, $\gamma = 1$).
\end{proposition}

\begin{proof}\allowdisplaybreaks
Let $u_{h,t} \coloneqq \sum_{\Delta=0}^{t-1} p_h(\Delta; t)\, v_{h, t-\Delta} \in \mathbb{R}^{d_v}$. Because $\mathbb{E}[v_{h, t-\Delta}\, v_{h, t-\Delta'}^\top] = \delta_{\Delta, \Delta'} \sigma_v^2 I_{d_v}$, expanding the outer product eliminates all cross-position terms:
\begin{align*}
\mathbb{E}\bigl[u_{h,t} u_{h,t}^\top\bigr]
&= \sum_{\Delta=0}^{t-1} \sum_{\Delta'=0}^{t-1} p_h(\Delta; t)\, p_h(\Delta'; t)\, \mathbb{E}\bigl[v_{h, t-\Delta}\, v_{h, t-\Delta'}^\top\bigr] \\
&= \left(\sum_{\Delta=0}^{t-1} p_h(\Delta; t)^2\right) \sigma_v^2 I_{d_v} \\
&= \frac{\sigma_v^2}{N_h(t)}\, I_{d_v}\,.
\end{align*}
Since $\bar{W}_{o,h}$ has i.i.d.\ zero-mean entries of variance~$\sigma_o^2$, we have $\mathbb{E}[\bar{W}_{o,h}^\top \bar{W}_{o,h}] = d\,\sigma_o^2 I_{d_v}$. Using independence between $\bar{W}_{o,h}$ and $u_{h,t}$ together with cyclic trace invariance yields
\begin{align*}
\mathbb{E}\|y_{h,t}\|_2^2
&= \gamma_h^2\, \mathbb{E}\!\left[\operatorname{Tr}\!\bigl(\bar{W}_{o,h} u_{h,t} u_{h,t}^\top \bar{W}_{o,h}^\top\bigr)\right] \\
&= \gamma_h^2\, \operatorname{Tr}\!\Bigl(\mathbb{E}\bigl[\bar{W}_{o,h}^\top \bar{W}_{o,h}\bigr]\, \mathbb{E}\bigl[u_{h,t} u_{h,t}^\top\bigr]\Bigr) \\
&= \gamma_h^2\, \operatorname{Tr}\!\left(d\,\sigma_o^2 I_{d_v} \cdot \frac{\sigma_v^2}{N_h(t)}\, I_{d_v}\right) \\
&= \frac{\gamma_h^2\, d\, d_v\, \sigma_o^2 \sigma_v^2}{N_h(t)}\,.
\end{align*}
For unscaled uniform causal attention ($\gamma = 1$, $p_{\mathrm{u}}(\Delta; t) = 1/t$), $N_{\mathrm{u}}(t) = \bigl(\sum_{\Delta=0}^{t-1} t^{-2}\bigr)^{-1} = t$, so averaging over $t \in \{1, \dots, T\}$ gives
\begin{equation*}
\frac{1}{T} \sum_{t=1}^{T} \mathbb{E}\|y_{\mathrm{u}, t}\|_2^2
= d\, d_v\, \sigma_o^2 \sigma_v^2 \left(\frac{1}{T} \sum_{t=1}^{T} \frac{1}{t}\right)
= \frac{d\, d_v\, \sigma_o^2 \sigma_v^2}{N_{\mathrm{u}}}\,.
\end{equation*}
Whenever $N_h(t_{\mathrm{mid}}) \le N_{\mathrm{u}}$, \Cref{eq:gamma} sets $\gamma_h^2 = N_h(t_{\mathrm{mid}}) / N_{\mathrm{u}}$, which cancels $N_h(t_{\mathrm{mid}})$ and yields $\mathbb{E}\|y_{h, t_{\mathrm{mid}}}\|_2^2 = d\, d_v\, \sigma_o^2 \sigma_v^2 / N_{\mathrm{u}} = \frac{1}{T}\sum_{t=1}^{T} \mathbb{E}\|y_{\mathrm{u}, t}\|_2^2$.
\end{proof}

\Cref{fig:app-math-validation}c validates per-head output rescaling against $8{,}192$ Monte Carlo draws of i.i.d.\ $\mathcal{N}(0, 1)$ token values at $t_{\mathrm{mid}} = 2049$.
Without rescaling, head $h = 0$ ($N_0 = 3.96$) writes with $116\times$ the variance of uniform causal attention ($N_{\mathrm{u}} = 460.5$); multiplying $\bar{W}_{o,h}$ by $\gamma_h$ ($\gamma_0 = 0.093$ to $\gamma_8 = 0.806$) matches all sharp heads to the $1.0\times$ reference while leaving $\gamma_h = 1$ on $h \ge 9$.
Across stacked layers, causal truncation ($0 \le \Delta < t$) breaks the two-sided Cauchy convolution semigroup~\citep{stein2003fourier}: convolving causal half-plane kernels of scales $\tau_a = 10.0$ and $\tau_b = 17.8$ yields an effective profile near $\tau \approx 35.0$ ($\mathrm{TV} = 0.09$, rather than $\tau_a + \tau_b = 27.8$ on $\mathbb{R}$), preventing single-layer collapse.

\subsection{Implementation Across Attention Variants}
\label{app:impl}
\label{app:arch-broadcast}

\begin{figure}[!htbp]
  \centering
  \includegraphics[width=0.76\textwidth]{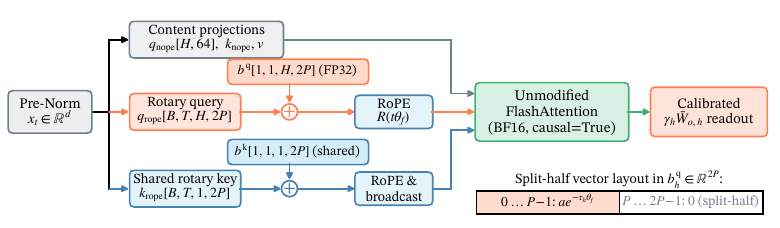}
  \caption{
    Pre-rotation bias injection and broadcast in decoupled MLA (MHA and GQA differ only in $k_{\mathrm{rope}}$ head count, $H$ or $G$ instead of $1$).
  }
  \label{fig:app-mla-broadcast}
\end{figure}

Because $e^{-\tau_h \theta_f}$ enters solely on the query bias $b^{\mathrm{q}}_h \in \mathbb{R}^{d_{\mathrm{rope}}}$, a single shared key bias $b^{\mathrm{k}} \in \mathbb{R}^{d_{\mathrm{rope}}}$ broadcasts across all $H$ query heads regardless of key sharing.
It applies identically to multi-head attention (MHA), grouped-query attention (GQA), and multi-head latent attention (MLA), adding $(H + 1)d_{\mathrm{rope}}$ scalars per block ($544$ per block, or $17{,}408$ total in $5$B).
In mixed precision, we evaluate \texttt{q\_rope.float() + wq\_bias} and \texttt{k\_rope.float() + wk\_bias} in FP32 immediately before RoPE and cast back to BF16 for unmodified \texttt{scaled\_dot\_product\_attention}.
Under split-half RoPE (\texttt{x.chunk(2, dim=-1)}), plane $f$'s coordinates sit at indices $f$ and $P + f$ ($2f$ and $2f + 1$ under interleaved RoPE), yielding the dataflow in \Cref{fig:app-mla-broadcast}.

\section{Experimental Details}
\label{app:setup-probes}
\label{app:repro-noise}

\subsection{Architecture and Training Hyperparameters}
\label{app:arch-hparams}

\Cref{tab:hparams} summarizes the $5$B model and optimization setup.
Each block applies pre-RMSNorm~\citep{zhang2019root,xiong2020layer} (including an internally normalized MLA KV bottleneck); residual-writing projections ($W_o$ and SwiGLU~\citep{shazeer2020glu} down-projections $w_2$) scale initialization by $1 / \sqrt{2L}$~\citep{radford2019language}, and independent per-tensor RNG streams keep all backbone initial weights bitwise identical when optional modules or biases are added.

In MoE Blocks~$1$--$31$, given normalized FFN input $z \in \mathbb{R}^d$, each routed expert $i \in \{1, \dots, E\}$ receives sigmoid affinity $s_i(z) = \sigma(w^{\mathrm{route}}_i \cdot z)$.
Top-$k$ routing~\citep{shazeer2017outrageously} selects $\mathcal{I}(z) = \operatorname{TopK}_k\bigl(s_i(z) + b^{\mathrm{route}}_i\bigr)$ via a zero-initialized non-gradient bias $b^{\mathrm{route}}_i$, combining the dense shared expert with renormalized affinities:
\begin{equation}
\label{eq:app-moe-forward}
y_{\mathrm{moe}}(z) = y_{\mathrm{shared}}(z) + s_r \sum_{i \in \mathcal{I}(z)} \frac{s_i(z)}{\sum_{j \in \mathcal{I}(z)} s_j(z)}\,\mathrm{Expert}_i(z)\,.
\end{equation}
After each step, global token counts $c_i$ ($\bar{c} = E^{-1}\sum_{j=1}^E c_j$) update $b^{\mathrm{route}}_i \leftarrow b^{\mathrm{route}}_i + \eta_b\,\operatorname{sign}(\bar{c} - c_i)$.

\begin{table}[!htbp]
  \caption{
    Architectural and pretraining hyperparameters for the $5$B sparse MoE model.
  }
  \label{tab:hparams}
  \vskip 0.08in
  \centering
  \small
  \setlength{\tabcolsep}{4.5pt}
  \begin{tabular*}{0.76\textwidth}{@{\extracolsep{\fill}}lr@{}}
    \toprule
    \textbf{Hyperparameter} & \textbf{$5$B Sparse MoE Model} \\
    \midrule
    Total / active parameters & $4.89$B / $0.244$B \\
    Layers $L$ (dense Block $0$ + MoE Blocks $1$--$31$) & $32$ ($1 + 31$) \\
    Hidden dimension $d$ / dense FFN width $d_{\mathrm{ffn}}$ & $768$ / $3{,}072$ \\
    MLA heads $H$ / KV latent rank $r_{\mathrm{kv}}$ & $16$ / $256$ \\
    Head dims ($d_{\mathrm{nope}},\, d_{\mathrm{rope}} = 2P,\, d_v$) & $64,\, 32\;(P=16),\, 96$ \\
    RoPE base $\theta_{\mathrm{base}}$ / step $\rho = \theta_{\mathrm{base}}^{1/P}$ & $10{,}000$ / $1.7783$ \\
    Routed experts $E$ / active top-$k$ / shared experts & $512$ / $8$ / $1$ \\
    Expert SwiGLU width $d_{\mathrm{expert}}$ / route scale $s_r$ & $128$ / $2.5$ \\
    Router bias update rate $\eta_b$ / RMSNorm $\epsilon_{\mathrm{norm}}$ & $10^{-3}$ / $10^{-6}$ \\
    Base init std $\sigma_0$ / residual readout std $\sigma_0/\sqrt{2L}$ & $0.02$ / $0.0025$ \\
    Vocabulary size $V$ (untied) / sequence length $T$ & $50{,}304$ / $4{,}096$ \\
    Global batch ($\text{sequences} \times T = \text{tokens/step}$) & $64 \times 4{,}096 = 262{,}144$ \\
    Peak LR / warmup steps / cosine horizon / min LR & $6\times 10^{-4}$ / $2$k / $90$k / $6\times 10^{-5}$ \\
    AdamW $(\beta_1, \beta_2)$ / weight decay / grad clip & $(0.9, 0.95)$ / $0.1$ / $1.0$ \\
    AdamW $\epsilon$ (sparsity-scaled $\epsilon_{\mathrm{expert}}$ control) & $10^{-8}$ ($3.91 \times 10^{-10}$) \\
    \bottomrule
  \end{tabular*}
\end{table}

All runs use FSDP2~\citep{zhao2023fsdp} mixed-precision training~\citep{micikevicius2018mixed,kalamkar2019bfloat16} (BF16 compute, FP32 gradient reductions and master states) with activation checkpointing~\citep{chen2016training}; weight decay applies to all $2$D/$3$D weight tensors (including $w^{\mathrm{route}}$ and ShortConv kernels), with zero weight decay on RMSNorm gains, $b^{\mathrm{route}}$, and pre-rotation biases $b^{\mathrm{q}}, b^{\mathrm{k}}$.

\subsection{Baseline Implementations and Kernel Variants}
\label{app:alt-kernels}

Every $5$B baseline and ablation variant modifies only the components below while sharing identical data order, seeds, and hyperparameters (\Cref{tab:hparams}).

\paragraph{Early-layer auxiliary supervision.}
\textbf{LLAL} passes Block~$1$'s post-MoE state $x_1$ through the shared final RMSNorm and output head to form $\mathcal{L}_{\mathrm{aux}}$, minimizing $\mathcal{L} + \lambda(s)\,\mathcal{L}_{\mathrm{aux}}$ with $\lambda(s) = 0.1\,\max(0,\, 1 - s / 4{,}000)$ over $0$-indexed steps $s < 4{,}000$.

\paragraph{Local context augmentation.}
\textbf{ShortConv}~\citep{so2021primer} applies a length-$3$ depthwise causal convolution over strictly preceding positions to normalized MoE inputs $z_t \in \mathbb{R}^d$ in Blocks~$1$--$19$: $z'_t = z_t + \sum_{\delta=1}^{3} w_{l,\delta} \odot z_{t-\delta}$ ($z_{t-\delta} = 0$ for $t \le \delta$, omitting $\delta = 0$).
Kernels $w_l \in \mathbb{R}^{d \times 3}$ initialize from $\mathcal{N}(0, 0.1^2)$ with weight decay $0.1$.

\paragraph{Unstructured positional input channel.}
\textbf{PosChannel} registers a fixed random vector $\xi_l \in \mathbb{R}^d$ ($\|\xi_l\|_2 = 0.5\sqrt{d}$) in Blocks~$0$--$19$ and adds the rotary slices of $W_{q,l} \xi_l$ and $W_{kv\text{-}a,l} \xi_l$ (in FP32) to all pre-rotation queries and keys.

\begin{figure}[!htbp]
  \centering
  \includegraphics[width=0.40\textwidth]{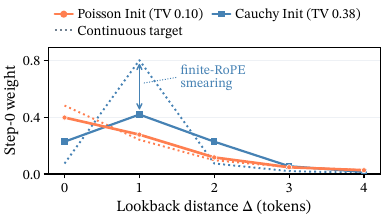}
  \caption{
    Step-$0$ attention weights of the most local head ($h = 0$, $\tau_0 = 1$) on $P = 16$ RoPE planes (solid) versus continuous target kernels (dotted; $\mathrm{TV}$ denotes total-variation error).
  }
  \label{fig:prior-ablations}
\end{figure}

\paragraph{Structured rotary initializations.}
All structured bias methods train pre-rotation biases at $1\times$ learning rate with zero weight decay:
\begin{itemize}
  \item \textbf{Local and Local (Shallow):} Set $b^{\mathrm{k}}_f = (\sqrt{12}, 0)^\top$ and rotate heads $h \in \{0, 1, 2, 3\}$ to integer offsets $\Delta_h = h + 1$ via $b^{\mathrm{q}}_{h,f} = \sqrt{12}\,\bigl(\cos((h+1)\theta_f),\, -\sin((h+1)\theta_f)\bigr)^\top$ ($b^{\mathrm{q}}_{h,f} = 0$ for $h \ge 4$), zeroing $W_{o,0:4} = 0$ across all $32$ blocks (\textbf{Local}) or Blocks~$0$--$19$ (\textbf{Local (Shallow)}).
  \item \textbf{Frequency Ladder:} Sets $b^{\mathrm{k}}_f = (\sqrt{12}, 0)^\top$ and $b^{\mathrm{q}}_{h,f} = \mathbf{1}[f \ge h]\,(\sqrt{12}, 0)^\top$ across all $16$ heads ($\alpha \approx 2.13$) with $W_o = 0$~\citep{bachlechner2021rezero}. In the LLAL hybrid, active planes $f \ge h$ additionally include a $+1$-token phase shift $\bigl(\cos\theta_f, -\sin\theta_f\bigr)^\top$.
  \item \textbf{Complex-pole Frullani kernel (Cauchy Init):} Evaluating \Cref{eq:app-complex-frullani} at $\zeta_h = (\beta + i\omega)\tau_h$ ($\beta > 0$, $\tau_h = \theta_{\mathrm{base}}^{h/H}$, $a^2 = 2\sqrt{d_{\mathrm{qk}}}\ln\rho$) with $b^{\mathrm{k}}_f = (a, 0)^\top$ induces shifted windows:
  \begin{equation*}
  b^{\mathrm{q}}_{h,f} = a e^{-\beta \tau_h\theta_f}\bigl(\cos(\omega \tau_h\theta_f),\, -\sin(\omega \tau_h\theta_f)\bigr)^\top\,,
  \qquad
  \kappa_h(\Delta) \propto \frac{1}{\beta^2\tau_h^2 + (\Delta - \omega\tau_h)^2}\,.
  \end{equation*}
  \textbf{Cauchy Init} sets $(\beta, \omega) = (1/\pi, 1)$ for narrower half-width $\tau_h/\pi$, incurring high-frequency truncation smearing at $P = 16$ ($\mathrm{TV} = 38.4\%, 18.6\%$ on $h = 0, 1$; \Cref{fig:prior-ablations}, \Cref{fig:app-rope-geometry}b), while otherwise matching Poisson Init ($\gamma_h \bar{W}_o$, $1\times$ bias LR, and standard $\epsilon = 10^{-8}$) and reaching similar step-$6$k metrics in \Cref{tab:app-6k-extra} without improving beyond run-to-run variation over hyperparameter-free \textbf{Poisson Init}.
\end{itemize}

\begin{table}[!htbp]
  \caption{
    Extended $5$B comparison at the shared $6{,}000$-step horizon, reporting step-$1$k, $2$k, and $6$k validation loss, active attention blocks in B1--19 and B20--31, mean attention \textbf{Stalled} parameters, and routed-expert \textbf{Active} layers (out of $31$, evaluated at step~$5$k) and \textbf{Stalled} parameters.
    Upper rows use $\epsilon = 10^{-8}$; lower rows use $\epsilon_{\mathrm{expert}} \approx 3.9 \times 10^{-10}$ ($^\dagger$).
  }
  \label{tab:app-6k-extra}
  \centering
  \begingroup
  \small
  \setlength{\tabcolsep}{4pt}
  \begin{tabular}{l*{8}{r}}
    \toprule
    & \multicolumn{3}{c}{\textbf{Validation Loss} $\downarrow$} & \multicolumn{3}{c}{\textbf{Attention}} & \multicolumn{2}{c}{\textbf{Routed Experts}} \\
    \cmidrule(lr){2-4} \cmidrule(lr){5-7} \cmidrule(l){8-9}
    \textbf{Method} & $1$k & $2$k & $6$k & \shortstack[r]{Active\\B1--19 $\uparrow$} & \shortstack[r]{Active\\B20--31 $\uparrow$} & \shortstack[r]{Stalled\\(\%) $\downarrow$} & \shortstack[r]{Active\\Layers $\uparrow$} & \shortstack[r]{Stalled\\(\%) $\downarrow$} \\
    \midrule
    Base & 4.0916 & 3.4947 & 3.0179 & 2 & 11 & 7.6 & 20 & 21.2 \\
    ShortConv & 4.1177 & 3.5029 & 2.9994 & 3 & 10 & 5.8 & 25 & 0.7 \\
    LLAL & 4.0760 & 3.4511 & 2.9800 & 4 & 11 & 9.3 & 19 & 0.1 \\
    PosChannel & 3.9383 & 3.4265 & 2.9669 & 11 & 3 & 4.5 & 31 & 2.0 \\
    Cauchy Init & 3.8723 & 3.3961 & 2.9382 & 19 & 11 & 0.0 & 31 & 0.4 \\
    Poisson Init & 3.8712 & 3.3886 & 2.9394 & 19 & 11 & 0.0 & 31 & 0.5 \\
    \midrule
    Poisson ($W_o = 0$)$^\dagger$ & 3.8530 & 3.3899 & 2.9452 & 14 & 12 & 0.0 & 31 & 1.1 \\
    Poisson Init$^\dagger$ & 3.8630 & 3.3940 & 2.9398 & 19 & 12 & 0.0 & 31 & 0.4 \\
    \bottomrule
  \end{tabular}
  \endgroup
\end{table}

\subsection{Evaluation Setup and Layerwise Metrics}
\label{app:metrics-def}

\begin{figure}[!htbp]
  \centering
  \includegraphics[width=0.76\textwidth]{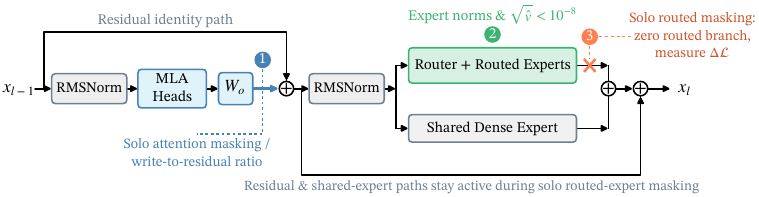}
  \caption{
    Block-level probe locations inside MoE Blocks~$1$--$31$: (1)~attention masking and write ratio, (2)~routed-expert norms and stalled updates, and (3)~solo routed-expert masking.
  }
  \label{fig:app-probe-map}
\end{figure}

\begin{figure}[!htbp]
  \centering
  \includegraphics[width=0.76\textwidth]{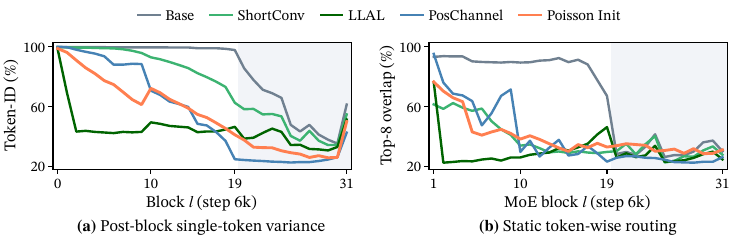}
  \caption{
    Step-$6$k depthwise context mixing and routing in $5$B pretraining (shading marks Blocks~$20$--$31$): \textbf{(a)}~single-token residual variance share and \textbf{(b)}~same-token top-$8$ routing overlap.
  }
  \label{fig:app-residual}
\end{figure}

All main training runs consume the exact same $23.6$B-token FineWeb-Edu pretraining stream ($90{,}000$ steps at $262{,}144$ tokens/step; $1.6$B and $5.2$B tokens for the controlled $6$k- and $20$k-step sweeps) in identical batch order, and validation loss is evaluated on a fixed held-out $4$M-token FineWeb-Edu validation set ($4{,}194{,}304$ tokens) shared identically across all runs.
\Cref{fig:app-probe-map} marks our block-level measurement points, and \Cref{fig:app-residual} contrasts step-$6$k context mixing and token-wise routing across depth.
Formally, our seven evaluation protocols and diagnostics are defined as follows:
\begin{enumerate}
  \item \textbf{Parameters with stalled updates (\Cref{fig:app-probe-map}, marker 2):} Coordinate-weighted fraction of routed-expert weights ($w_1, w_2, w_3$) or attention projections ($W_q, W_{kv\text{-}a}, W_{kv\text{-}b}, W_o$) in block $l$ with $\sqrt{v_s} < 10^{-8}$ at step $s$. Because $\beta_2 = 0.95$ gives $1 - \beta_2^s > 0.999997$ by $s = 250$, $\sqrt{v_s}$ and $\sqrt{\hat{v}_s}$ agree to six digits.
  \item \textbf{Solo attention and solo routed-expert masking (\Cref{fig:app-probe-map}, markers 1 \& 3):} Validation loss increase $\Delta\mathcal{L}_l = \mathcal{L}_{\mathrm{masked}}(l) - \mathcal{L}$ when zeroing either block $l$'s attention output $a_l \leftarrow 0$ ($524{,}288$ tokens) or only its routed-expert branch while keeping residual skips and the shared expert active ($2{,}097{,}152$ tokens)~\citep{veit2016residual,michel2019sixteen}. Block $l \in \{1, \dots, 31\}$ counts as contributing when $\operatorname{round}(\Delta\mathcal{L}_l, 3) \ge 0.005$~nats.
  \item \textbf{Single-token residual variance share (\Cref{fig:app-residual}a):} Over $65{,}536$ validation tokens, let $\mathcal{V}_{\ge 20}$ denote token types occurring $n_w \ge 20$ times, $\bar{x}_{l,w}$ the mean post-block state over occurrences of $w$, and $\bar{x}_l$ the grand mean across $\mathcal{V}_{\ge 20}$:
  \begin{equation*}
  \frac{\sum_{w \in \mathcal{V}_{\ge 20}} n_w \|\bar{x}_{l,w} - \bar{x}_l\|_2^2}{\sum_{t:\,w_t \in \mathcal{V}_{\ge 20}} \|x_{l,t} - \bar{x}_l\|_2^2}\,.
  \end{equation*}
  \item \textbf{Same-token top-$8$ routing overlap and load violation (\Cref{fig:app-residual}b):} Over $131{,}072$ validation tokens, for each $w \in \mathcal{V}_{\ge 20}$ we compute the fraction of its $8 n_w$ routed-expert selections falling into $w$'s $8$ most frequent experts and average across $w$ (shuffled-label baseline on $E = 512$: $8.3\%$--$12.0\%$). Per-step load violation in block $l$ is $\max_{1 \le i \le E}(c_{l,i} - \bar{c}_l) / \bar{c}_l$.
  \item \textbf{$512$-head specialization metrics (\Cref{tab:head-specialization,fig:app-heads-full}):} Over $4$ validation sequences ($T = 4096$, $1$-indexed queries $t \in \{65, \dots, T\}$, lookbacks $0 \le \Delta < t$), write $p_t(\Delta) = p_{l,h}(t, t-\Delta)$ ($0$ for $\Delta \ge t$) and $\bar{p}(\Delta) = \mathbb{E}_{t \ge 65}[p_t(\Delta)]$. Each head is classified by normalized entropy (\textbf{Focused}: $\mathcal{H}_{l,h} < 0.6$; \textbf{Uniform}: $\mathcal{H}_{l,h} > 0.9$), output norm share (\textbf{Active}), and pure-positional $t - 1$ concentration (\textbf{Prev.})~\citep{voita2019analyzing,olsson2022context}:
  \begin{align*}
  \text{\textit{Foc.\ / Unif.:}}\quad & \mathcal{H}_{l,h} = \mathbb{E}_{t \ge 65}\!\Bigl[-\frac{1}{\ln t}\sum_{\Delta=0}^{t-1} p_t(\Delta)\ln p_t(\Delta)\Bigr]\,, \\[4pt]
  \text{\textit{Act.:}}\quad & \frac{\mathbb{E}_{t \ge 65}\|W_{o,l,h} o_{l,h,t}\|_2}{\sum_{h'=0}^{H-1} \mathbb{E}_{t \ge 65}\|W_{o,l,h'} o_{l,h',t}\|_2} > 0.03
  \quad\Bigl(o_{l,h,t} = \textstyle\sum_{\Delta=0}^{t-1} p_t(\Delta)\, v_{l,h,t-\Delta}\Bigr)\,, \\[4pt]
  \text{\textit{Prev.:}}\quad & \bar{p}(1) \ge 0.30
  \quad\text{and}\quad
  \frac{\mathbb{E}_{t \ge 65}\!\bigl[\sum_{\Delta=0}^{63}\min(p_t(\Delta),\, \bar{p}(\Delta))\bigr]}{\sum_{\Delta=0}^{63}\bar{p}(\Delta)} > 0.60\,.
  \end{align*}
  Each head's empirical median lookback is extracted from $\bar{p}$ using exact cumulative mass on $0 \le \Delta < 64$ and log-linear interpolation across $[64, 128), \dots, [2048, 4096)$, and \textbf{Scale $r$} averages within-block Spearman correlation~\citep{spearman1904proof} between $h \in \{0, \dots, 15\}$ and median lookback across all $32$ blocks.
  \item \textbf{Token-shared energy and local positional selectivity (\Cref{sec:analysis}):} Across all $32$ blocks on the validation probe split, token-shared residual and rotary-key energy fractions average $\|\bar{x}_l\|_2^2 / \mathbb{E}_t\|x_{l,t}\|_2^2$ (post-RMSNorm attention input $x_{l,t}$) and $\|\bar{k}_l\|_2^2 / \mathbb{E}_t\|k_{l,t}\|_2^2$ (bias-free rotary key projection $k_{l,t}$). Local selectivity averages across blocks $\max_h\bigl[s^{\mathrm{shared}}_{l,h}(1) - \operatorname{median}_{\Delta \in [2, 64]} s^{\mathrm{shared}}_{l,h}(\Delta)\bigr]$, where $s^{\mathrm{shared}}_{l,h}(\Delta)$ evaluates \Cref{eq:pos-logit} on total shared query--key means ($\bar{q}_{l,h} + b^{\mathrm{q}}_{l,h},\, \bar{k}_l + b^{\mathrm{k}}_l$), biases alone ($b^{\mathrm{q}}_{l,h}, b^{\mathrm{k}}_l$), or bias-free content means alone ($\bar{q}_{l,h}, \bar{k}_l$).
  \item \textbf{Zero-shot downstream evaluation and shallow-expert masking (\Cref{tab:downstream-90k,tab:app-downstream-masking}):} Final checkpoints are evaluated zero-shot ($0$-shot) with \texttt{lm-evaluation-harness} across eight standard benchmarks: HellaSwag~\citep{zellers2019hellaswag}, PIQA~\citep{bisk2020piqa}, ARC-Easy and ARC-Challenge~\citep{clark2018arc}, SciQ~\citep{welbl2017sciq}, WinoGrande~\citep{sakaguchi2021winogrande}, OpenBookQA~\citep{mihaylov2018openbookqa}, and LAMBADA (\texttt{lambada\_openai})~\citep{paperno2016lambada}. Following standard harness defaults, we report byte-length-normalized accuracy (\texttt{acc\_norm}) on HellaSwag, PIQA, ARC-Easy, ARC-Challenge, SciQ, and OpenBookQA, accuracy (\texttt{acc}) on WinoGrande, and both accuracy (\texttt{acc}) and perplexity on LAMBADA. In the shallow-expert lesion cohorts (\textbf{Mask B1--3} and \textbf{Mask B1--6}), the routed-expert sum in \Cref{eq:app-moe-forward} is zeroed at inference across Blocks~$1$--$3$ or Blocks~$1$--$6$ while keeping shared experts and residual skip connections intact.
\end{enumerate}

\subsection{Run-to-Run Numerical Stability}
\label{app:rerun-drift}

Because distributed FSDP2 reductions accumulate small non-deterministic floating-point differences~\citep{summers2021nondeterminism}, we calibrate numerical drift across two independent $20{,}000$-step runs of $5$B Base with identical code, seed ($0$), and batch order (\Cref{tab:rerun-drift}).
Validation loss drift narrows to $0.0012$--$0.0016$~nats over steps $16$k--$19$k, an order of magnitude smaller than \textbf{Poisson Init}'s $0.019$--$0.108$-nat gains over baselines at step~$90$k ($0.024$--$0.085$~nats at step~$20$k) and $5$--$7\times$ smaller than its $0.0080$-nat gain over $W_o = 0$.

\newpage
\begin{table}[!t]
  \caption{
    Run-to-run numerical drift across two identical $20{,}000$-step executions of $5$B Base.
  }
  \label{tab:rerun-drift}
  \vskip 0.08in
  \centering
  \small
  \setlength{\tabcolsep}{4pt}
  \begin{tabular*}{0.90\textwidth}{@{\extracolsep{\fill}}llrrr@{}}
    \toprule
    \textbf{Metric} & \textbf{Window / Step} & \textbf{Run 1} & \textbf{Run 2} & \textbf{Absolute Gap} \\
    \midrule
    Validation loss ($5$ eval points) & Steps $1$k--$6$k & --- & --- & $0.0025$--$0.0107$ \\
    Validation loss ($7$ eval points) & Steps $7$k--$14$k & --- & --- & $0.0016$--$0.0033$ \\
    Validation loss ($4$ eval points) & Steps $16$k--$19$k & --- & --- & $0.0012$--$0.0016$ \\
    Early / mid validation loss & Step $6{,}000$ / $12{,}000$ & $3.0221$ / $2.8659$ & $3.0180$ / $2.8636$ & $0.0041$ / $0.0023$ \\
    Late validation loss & Step $16{,}000$ / $19{,}000$ & $2.8170$ / $2.7886$ & $2.8155$ / $2.7874$ & $0.0015$ / $0.0012$ \\
    Stalled routed experts (mean / worst, \%) & Step $6{,}000$ & $20.70$ / $69.1$ & $21.23$ / $77.3$ & $0.53$ / $8.2$ \\
    Joint B1--6 routed-expert masking $\Delta\mathcal{L}$ & Step $5{,}000$ & $+0.062$ & $+0.113$ & $0.051$ \\
    \bottomrule
  \end{tabular*}
\end{table}

\section{Limitations}
\label{app:limitations}

First, our closed-form initialization relies on RoPE's logarithmically spaced frequency planes in standard Transformer stacks, so extending it to non-rotary positional encodings or less conventional paradigms such as looped attention remains open. Second, our controlled pretraining runs use AdamW at the $5$B scale. Although orthogonalized or norm-constrained optimizers such as Muon and Hyperball prevent weight-norm shrinkage, they do not resolve the upstream RoPE saddle point on their own, and testing Poisson Init with these optimizers and at larger training scales remains future work.

\end{document}